\documentclass[11pt]{article}
\usepackage[margin=0.88in]{geometry}
\usepackage{amsmath,amssymb,amsthm,bm,mathtools,booktabs,array,graphicx,subcaption,hyperref,longtable,enumitem,algorithm,algpseudocode,float}
\usepackage{tikz}
\usetikzlibrary{decorations.pathmorphing,patterns,arrows.meta}
\usepackage[T1]{fontenc}
\usepackage{lmodern}
\hypersetup{colorlinks=true,linkcolor=blue,citecolor=blue,urlcolor=blue}
\allowdisplaybreaks
\newcommand{\studyfigure}[1]{%
\IfFileExists{Figures/#1}{\includegraphics[width=\linewidth]{Figures/#1}}{%
\IfFileExists{#1}{\includegraphics[width=\linewidth]{#1}}{%
\fbox{\parbox[c][.19\textheight][c]{.93\linewidth}{\centering Figure placeholder\\[5pt]\texttt{\detokenize{#1}}}}}}}
\newcommand{\E}{\mathbb E}
\newcommand{\Cov}{\operatorname{Cov}}
\newcommand{\tr}{\operatorname{tr}}
\newcommand{\I}{\mathbf I}
\newcommand{\bD}{\mathbf D}
\newcommand{\bq}{\mathbf q}
\newcommand{\bc}{\mathbf c}
\newcommand{\bE}{\mathbf E}
\newcommand{\br}{\mathbf r}
\newcommand{\be}{\mathbf e}
\newcommand{\ba}{\mathbf a}
\newcommand{\bz}{\mathbf z}
\newcommand{\bff}{\mathbf f}
\newcommand{\bM}{\mathbf M}
\newcommand{\bT}{\mathbf T}
\newcommand{\bS}{\mathbf S}
\newcommand{\bC}{\mathbf C}
\newcommand{\bF}{\mathbf F}
\newcommand{\bJ}{\mathbf J}
\newcommand{\bH}{\mathbf H}
\newcommand{\bG}{\mathbf G}
\newcommand{\bP}{\mathbf P}
\newcommand{\bR}{\mathbf R}
\newcommand{\bQ}{\mathbf Q}
\newcommand{\bx}{\mathbf x}
\newcommand{\by}{\mathbf y}
\newcommand{\bd}{\mathbf d}
\newcommand{\bv}{\mathbf v}
\newcommand{\bw}{\mathbf w}
\newcommand{\bK}{\mathbf K}
\newcommand{\bU}{\mathbf U}
\newcommand{\bL}{\mathbf L}
\newcommand{\sA}{\mathcal A}
\newcommand{\bV}{\mathbf V}

\algrenewcommand\algorithmicrequire{\textbf{Inputs:}}
\algrenewcommand\algorithmicensure{\textbf{Outputs:}}
\title{Jacobian-Based versus Unscented Nonlinear Recursive Input-Rejection Estimation:\\Joint Identification of Stiffness, Damping, and Bouc--Wen Hysteresis}
\author{Ibrahim Engin Taze, Martin Masanes Didyk, Yashar Eftekhar Azam\\\small Department of Civil and Environmental Engineering, University of New Hampshire, USA}
\date{December 10, 2026}
\begin{document}
\maketitle
\begin{abstract}
Output-only structural state--parameter identification is complicated by unknown excitation. This study develops an unscented realization of the nonlinear recursive input-rejection estimator (NRIRE), replacing first-order Jacobian moment propagation with two unscented transformations while preserving algebraic input rejection. Neither method requires an input evolution model or an explicit input estimate. The gain minimizes the posterior covariance within the retained input-free linear correction subspace under the adopted moment approximation. Numerical verification establishes the affine-limit equivalence and the input-cancellation identities. Two three-story shear-building benchmarks are investigated: a linear mechanical system with unknown stiffness and damping, and a system with first-story Bouc--Wen hysteresis in which the internal state and three shape parameters are additionally estimated. Both algorithms are independently tuned on training records and evaluated on four held-out realizations per damage and noise condition. All 64 held-out runs complete successfully. Stiffness identification is comparable, while the unscented method reduces the mean final joint parameter error from 13.025\% to 10.696\% in the damaged hysteretic benchmark under elevated noise. The Jacobian method performs better in the healthy hysteretic benchmark under baseline noise. These preliminary results demonstrate feasibility and scenario-dependent trade-offs, rather than universal superiority. The detailed derivation distinguishes exact input cancellation from approximate nonlinear statistical moments.
\end{abstract}

\section{Introduction}
Unknown operational loads are a major challenge for recursive structural parameter identification. Estimating a load by random-walk augmentation can increase the dimension and impose a prior with uncertain physical justification. Input-rejection estimation instead seeks to cancel explicit unknown-input terms algebraically, building on early minimum-variance linear estimation work \cite{Kitanidis}. The nonlinear recursive input-rejection estimator (NRIRE) extends this principle to augmented state--parameter estimation through local Jacobian linearization \cite{MasanesJEM}. The proposed unscented realization retains the input-rejection structure of NRIRE and does not augment the unknown force. It asks a narrower question: whether replacing first-order Jacobian moments by unscented-transform (UT) moments \cite{Julier} offers improvements in convergence, accuracy, robustness, or implementation complexity while retaining exactly the same input-rejection constraints.

The comparison is especially relevant for genuinely nonlinear constitutive behavior. If nonlinearities enter only through parameter-dependent linear matrices, Jacobian and sigma-point methods may produce similar approximations near a well-known state. A first-story Bouc--Wen element produces nonlinear dependence on velocity, the hysteretic internal variable, and its shape coefficients, allowing a more informative test. Importantly, estimating stiffness alone with known damping and hysteretic properties would make the identification task less demanding. Both candidates therefore estimate the same physical parameters and use the same measurements, excitation realizations, initialization, parameter positivity convention, and numerical integration.

The specific objectives are to (i) derive an unscented nonlinear recursive input-rejection estimator while preserving the original input-rejection constraints, (ii) compare all stiffness, damping, and hysteretic parameter histories, (iii) diagnose sensitivity to covariance and UT tuning, (iv) identify the implications of lagged measurement reuse for uncertainty propagation, and (v) delineate the scope of the preliminary numerical evidence.

\section{Problem formulation and exact input cancellation}
We adopt the timing and direct-feedthrough convention of the accepted NRIRE formulation:
\begin{align}
\bx_k&=f_{k-1}(\bx_{k-1})+\bG_{k-1}\bd_{k-1}+\bw_{k-1},\label{eq:process}\\
\by_k&=h_k(\bx_k)+\bH_k\bd_k+\bv_k.\label{eq:measurement}
\end{align}
The process and sensor noises are modeled as zero-mean white noises with covariances $\bQ_{k-1}$ and $\bR_k$, mutually independent and independent of the initial state. The augmented state may include unknown physical parameters; the applied force $\bd_k$ has no evolution model and is not assigned a probability distribution. Assume, for this construction, that $\bG_k,\bH_k$ are known over each step and $\bH_k\in\mathbb R^{p\times m}$ has full column rank. Define the left inverse and input-rejection matrices
\begin{align}
\bE_k&=(\bH_k^T\bH_k)^{-1}\bH_k^T,&
\bL_k&=\bG_k\bE_k,&
\bD_k&=\I_p-\bH_k\bE_k.
\end{align}
Then $\bL_k\bH_k=\bG_k$ and $\bD_k\bH_k=\mathbf0$. With
\begin{equation}\sA_{k-1}(\bx)=f_{k-1}(\bx)-\bL_{k-1}h_{k-1}(\bx),\label{eq:A}\end{equation}
the adopted recursive moment-based predictor is
\begin{equation}\hat\bx_k^-=\bar\ba_k+\bL_{k-1}\by_{k-1}.\label{eq:prediction}\end{equation}
Here $\bar\ba_k$ approximates the transformed state mean: the Jacobian implementation evaluates $\sA_{k-1}$ at the previous posterior estimate, whereas the unscented implementation uses weighted sigma-point evaluations. Neither expression is asserted to be the exact conditional mean given the complete measurement history. Substituting the observation into the state equation cancels the explicit input term regardless of the choice of moment approximation. Let $\bU_k\in\mathbb R^{p\times(p-m)}$ have orthonormal columns spanning $\ker\bH_k^T$. Then $\bD_k=\bU_k\bU_k^T$ and the projected innovation $\bU_k^T(\by_k-\bar\by_k)$ excludes the current input exactly. These statements concern explicit input terms in the error equations, not invariance of the actual structural response to excitation.
\subsection{Jacobian-based NRIRE}
With
\begin{align}
\bJ_{\sA,k-1}&=\left.\frac{\partial \sA_{k-1}(\bx)}{\partial\bx}\right|_{\bx=\hat\bx_{k-1}^{+}}\notag\\
&=\left[\frac{\partial f_{k-1}}{\partial\bx}-\bL_{k-1}\frac{\partial h_{k-1}}{\partial\bx}\right]_{\bx=\hat\bx_{k-1}^{+}},\\
\bC_k&=\left.\frac{\partial h_k(\bx)}{\partial\bx}\right|_{\bx=\hat\bx_k^{-}},
\end{align}
the Jacobian-based NRIRE recursion approximates the prediction covariance by
\begin{equation}\bP_k^-\approx\bJ_{\sA,k-1}\bP_{k-1}^+\bJ_{\sA,k-1}^T+\bQ_{k-1}+\bL_{k-1}\bR_{k-1}\bL_{k-1}^T.\label{eq:jpred}\end{equation}
The measurement moment approximations are $\bar\by_k=h_k(\hat\bx_k^-)$, $\bP_{xy,k}=\bP_k^-\bC_k^T$, and $\bP_{yy,k}=\bC_k\bP_k^-\bC_k^T$. Equation~\eqref{eq:jpred} retains the measurement-induced noise contribution and adopts the original cross-covariance omission; its limitations are analyzed in Appendix~\ref{app:correlation}.

\subsection{Unscented NRIRE}
The unscented estimator first constructs $2n+1$ state sigma points around $(\hat\bx_{k-1}^+,\bP_{k-1}^+)$ and propagates them through $\sA_{k-1}$, yielding mean $\bar\ba_k$ and covariance $\bP_{aa,k}$. The unscented time update is
\begin{align}
\hat\bx_k^-&=\bar\ba_k+\bL_{k-1}\by_{k-1},\\
\bP_k^-&\approx\bP_{aa,k}+\bQ_{k-1}+\bL_{k-1}\bR_{k-1}\bL_{k-1}^T.\label{eq:utpred}
\end{align}
A second sigma-point propagation through $h_k$ produces $\bar\by_k$, $\bP_{xy,k}$, and $\bP_{yy,k}$. With $\bS_k=\bP_{yy,k}+\bR_k$, the projected gain is
\begin{equation}\boxed{\bK_k=\bP_{xy,k}\bU_k(\bU_k^T\bS_k\bU_k)^{\dagger}\bU_k^T,\qquad\bK_k\bH_k=\mathbf0.}\label{eq:gain}\end{equation}
Here $\dagger$ denotes a pseudoinverse, implemented by truncated SVD when appropriate. The posterior estimates satisfy
\begin{align}
\hat\bx_k^+&=\hat\bx_k^-+\bK_k(\by_k-\bar\by_k),\label{eq:postmean}\\
\bP_k^+&\approx\bP_k^- -\bK_k\bP_{xy,k}^T-\bP_{xy,k}\bK_k^T+\bK_k\bS_k\bK_k^T.\label{eq:post}
\end{align}
Every Jacobian from the original covariance recursion is replaced by directly evaluated UT moments. The complete derivation, including dimensions and covariance algebra, is in Appendix~\ref{app:derivation}.

\subsection{Derivation outline: unscented input-rejection estimation}\label{sec:implementation}
The extension from the Jacobian-based NRIRE to its unscented counterpart is obtained by replacing the first-order approximations of the nonlinear state and observation moments, \emph{without changing the algebraic input-rejection constraints}. The derivation proceeds in five steps; the detailed moment calculations and covariance identities are provided in Appendix~\ref{app:derivation}.

\paragraph{Step 1: Eliminate the unknown input.}
The full-column-rank direct-feedthrough matrix admits the left inverse $\bE_{k-1}$ introduced above. Substituting the previous observation into the process equation yields the exact identity
\begin{equation}
\bx_k=\sA_{k-1}(\bx_{k-1})+\bL_{k-1}\by_{k-1}+\bw_{k-1}-\bL_{k-1}\bv_{k-1},
\label{eq:mainidentity}
\end{equation}
where $\sA_{k-1}=f_{k-1}-\bL_{k-1}h_{k-1}$. The unknown excitation cancels because $\bL_{k-1}\bH_{k-1}=\bG_{k-1}$. This is an algebraic result and does not require either a Jacobian or a statistical model of the excitation.

\paragraph{Step 2: Propagate the state distribution through the rejection operator.}
A first unscented transformation uses $2n+1$ sigma points representing the previous augmented-state estimate and covariance. Propagating these points through $\sA_{k-1}$ gives $\bar\ba_k$ and $\bP_{aa,k}$. Their insertion in Eq.~\eqref{eq:mainidentity} gives the state prediction in Eq.~\eqref{eq:prediction} and covariance in Eq.~\eqref{eq:utpred}. For a controlled comparison with the original NRIRE, this covariance uses the same approximation regarding the measurement noise reused in the time update; Appendix~\ref{app:correlation} discusses the omitted cross-covariance.

\paragraph{Step 3: Form a nonlinear measurement prediction.}
A \emph{new} sigma-point distribution is constructed from $(\hat\bx_k^-,\bP_k^-)$ and propagated through $h_k$. The resulting predicted observation moments are $\bar\by_k$, $\bP_{yy,k}$, and $\bP_{xy,k}$. Importantly, these are moments of the nonlinear observation function rather than products involving an analytical or statistical Jacobian. With $\bU_k^T\bH_k=\mathbf0$, the projected innovation
\begin{equation}
\br_k^\perp=\bU_k^T(\by_k-\bar\by_k)
\label{eq:projectedinnovation}
\end{equation}
contains no unknown-input contribution.

\paragraph{Step 4: Determine the input-rejecting minimum-variance gain.}
Let $\bar\bK_k\in\mathbb R^{n\times(p-m)}$ map the projected innovation to the state correction. Its approximate innovation covariance and state--innovation cross-covariance are
\begin{equation}
\bm\Omega_k=\bU_k^T(\bP_{yy,k}+\bR_k)\bU_k,
\qquad
\bC_{x\perp,k}=\bP_{xy,k}\bU_k.
\label{eq:projectedmoments}
\end{equation}
Minimizing the trace of
\begin{equation}
\bP_k^+(\bar\bK_k)=\bP_k^- -\bar\bK_k\bC_{x\perp,k}^T-\bC_{x\perp,k}\bar\bK_k^T
+\bar\bK_k\bm\Omega_k\bar\bK_k^T
\label{eq:projectedposterior}
\end{equation}
with respect to $\bar\bK_k$ yields the normal equation $\bar\bK_k\bm\Omega_k=\bC_{x\perp,k}$. For positive-definite $\bm\Omega_k$, the solution uses its inverse. For a positive-semidefinite singular matrix, the full normal equation is solvable only if $\bC_{x\perp,k}$ vanishes on its null space. With compatible moments, or with optimization restricted to the retained positive singular directions, the gain is
\begin{equation}
\bar\bK_k=\bC_{x\perp,k}\bm\Omega_k^{\dagger},\qquad
\bK_k=\bar\bK_k\bU_k^T,\qquad\bK_k\bH_k=\mathbf0.
\label{eq:highlevelgain}
\end{equation}
For numerical truncation, the dagger in this expression denotes the inverse on retained positive singular directions and zero on discarded directions; the full constrained minimization and its qualification for approximate nonlinear moments appear in Appendix~\ref{app:derivation}.

\paragraph{Step 5: Correct the state and propagate uncertainty.}
The posterior mean and covariance follow Eqs.~\eqref{eq:postmean}--\eqref{eq:post} using the input-rejecting gain. The procedure is repeated for successive measurements, updating all physical states and unknown parameters jointly. The two estimators share the same rejection mechanism, observations, and augmented parameterization. Their principal mathematical difference is the evaluation of nonlinear moments; numerical stabilization and tuned settings may also differ.

\subsection{Recursive algorithm}\label{sec:algorithm}
Algorithm~\ref{alg:ut-rbe} summarizes the mathematical recursion. It is intentionally expressed in terms of state distributions, transformations, and covariance matrices rather than software-specific instructions. Appendix~\ref{app:derivation} gives the sigma-point locations, weights, cross-covariance expressions, and trace-minimization details needed for independent implementation.
\begin{algorithm}[htbp]
\caption{Unscented nonlinear recursive input-rejection estimator}\label{alg:ut-rbe}
\begin{algorithmic}[1]
\Require $\hat\bx_0^+,\bP_0^+$; measurements $\by_{0:N}$; functions $f_k,h_k$; matrices $\bG_k,\bH_k,\bQ_k,\bR_k$; UT weights.
\Ensure $\hat\bx_k^+,\bP_k^+$ for $k=1,\ldots,N$.
\For{$k=1,\ldots,N$}
\State Form $\bE_{k-1}=\bH_{k-1}^{\dagger}$, $\bL_{k-1}=\bG_{k-1}\bE_{k-1}$, and $\sA_{k-1}=f_{k-1}-\bL_{k-1}h_{k-1}$.
\State Generate sigma points from $(\hat\bx_{k-1}^+,\bP_{k-1}^+)$ and propagate them through $\sA_{k-1}$.
\State Obtain $\bar\ba_k,\bP_{aa,k}$; calculate the predicted mean $\hat\bx_k^-$ and covariance $\bP_k^-$ from the unscented time-update equations.
\State Generate new sigma points from $(\hat\bx_k^-,\bP_k^-)$ and propagate them through $h_k$.
\State Evaluate $\bar\by_k,\bP_{yy,k},\bP_{xy,k}$ from the unscented moments.
\State Determine $\bU_k$ such that $\bU_k^T\bH_k=0$, and form $\bm\Omega_k,\bC_{x\perp,k}$ from Eq.~\eqref{eq:projectedmoments}.
\State Obtain $\bK_k=\bC_{x\perp,k}\bm\Omega_k^{\dagger}\bU_k^T$ in the retained projected measurement subspace.
\State Update $\hat\bx_k^+,\bP_k^+$ using the projected innovation and posterior covariance equations.
\EndFor
\end{algorithmic}
\end{algorithm}

The first and second unscented transformations must be based on their respective posterior and predicted distributions. For the $12$-state linear benchmark and the $16$-state Bouc--Wen benchmark, each transformation respectively contains 25 and 33 sigma points. The input-rejection identities hold independently of the sigma-point approximation, but parameter observability, covariance calibration, and nonlinear unbiasedness do not follow automatically. When the projected innovation covariance is poorly conditioned, truncation alters the effective measurement information and should be applied and reported consistently in both estimators.

\section{Three-story structural benchmarks}
\subsection{Common physics, unknown force, and observations}
\begin{figure}[htbp]
\centering
\begin{tikzpicture}[
    font=\small, >=Stealth,
    mass/.style={draw, thick, fill=gray!12, minimum width=3.6cm, minimum height=0.45cm, inner sep=0pt},
    spring/.style={thick, decorate, decoration={coil, aspect=0.4, segment length=4pt, amplitude=3pt}},
    sensor/.style={draw, thick, fill=blue!8, minimum size=0.32cm, inner sep=1pt}
]
\fill[pattern=north east lines] (-2.1,-0.25) rectangle (2.1,0);
\draw[very thick] (-2.1,0) -- (2.1,0);
\node[below] at (0,-0.30) {Fixed base};
\foreach \i in {1,2,3}{
    \node[mass] (m\i) at (0,2*\i) {$m_{\i}$};
}
\foreach \i in {1,2,3}{
    \pgfmathsetmacro{\yb}{2*(\i-1)+ifthenelse(\i>1,0.225,0)}
    \pgfmathsetmacro{\yt}{2*\i-0.225}
    \pgfmathsetmacro{\ym}{(\yb+\yt)/2}
    \ifnum\i=1
        \draw[thick,orange!80!black] (-0.95,\yb) -- (-0.95,\ym-0.30);
        \draw[thick,orange!80!black,fill=orange!8] (-1.20,\ym-0.30) rectangle (-0.70,\ym+0.30);
        \node[orange!80!black] at (-0.95,\ym) {$r_{1e}$};
        \draw[thick,orange!80!black] (-0.95,\ym+0.30) -- (-0.95,\yt);
        \node[left,align=right] at (-1.35,\ym) {$k_1$ (LIN)\\Bouc--Wen (BW)};
    \else
        \draw[thick] (-0.95,\yb) -- (-0.95,\yb+0.15);
        \draw[spring] (-0.95,\yb+0.15) -- (-0.95,\yt-0.15);
        \draw[thick] (-0.95,\yt-0.15) -- (-0.95,\yt);
        \node[left] at (-1.20,\ym) {$k_{\i}$};
    \fi
    \draw[thick] (0.95,\yb) -- (0.95,\ym-0.30);
    \draw[thick] (0.70,\ym+0.15) -- (0.70,\ym-0.30) -- (1.20,\ym-0.30) -- (1.20,\ym+0.15);
    \draw[thick] (0.75,\ym) -- (1.15,\ym);
    \draw[thick] (0.95,\ym) -- (0.95,\yt);
    \node[right] at (1.30,\ym) {$c_{\i}$};
}
\draw[->,very thick,red!75!black] (-3.5,6) -- (m3.west);
\node[above,red!75!black] at (-2.65,6) {$d(t)$};
\foreach \i in {1,2,3}{
    \node[sensor] (a\i) at (2.35,2*\i) {\scriptsize A};
    \draw[thick] (m\i.east) -- (a\i.west);
    \node[right=4pt,blue!70!black] at (a\i.east) {$\ddot q_{\i}^{\mathrm{abs}}$};
    \draw[->,thick] (-0.5,2*\i+0.48) -- (0.5,2*\i+0.48);
    \node[above] at (0,2*\i+0.48) {$q_{\i}$};
}
\node[sensor,fill=green!10] (disp) at (2.35,2.75) {\scriptsize D};
\draw[thick] (disp.west) -| (1.50,2.225);
\node[right=4pt,green!40!black] at (disp.east) {$q_1$};
\node[draw,rounded corners=2pt,align=left,inner sep=7pt,anchor=north] at (0,-0.85) {
    \textcolor{blue!70!black}{A}: Accelerometer\\
    \textcolor{green!40!black}{D}: Displacement sensor\\
    \textcolor{red!75!black}{$d(t)$}: Unknown applied force
};
\end{tikzpicture}
\caption{Three-story shear-building benchmark. The unknown external force acts at the third floor. The measured responses consist of first-floor displacement and absolute accelerations at all three floors. The first-story nonviscous restoring element $r_{1e}$ is linear in the LIN benchmark and hysteretic in the BW benchmark. All viscous damping elements remain linear.}
\label{fig:schematic}
\end{figure}
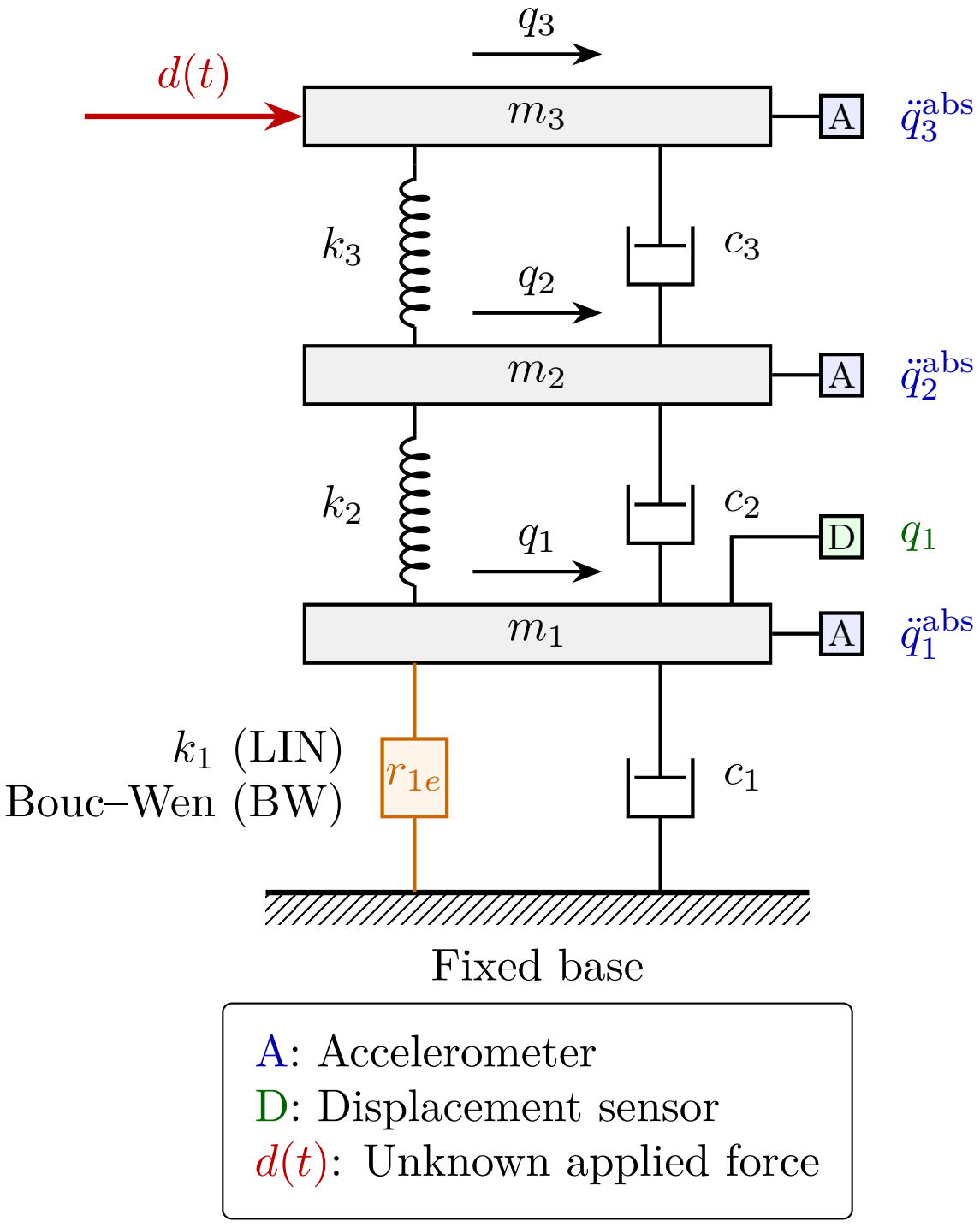

Let $q_i$, $\dot q_i$ denote floor displacement and velocity relative to a fixed base; the benchmark excitation is an unknown \emph{applied force} at the third floor. Since the base is fixed, the measured floor accelerations are absolute accelerations in the inertial frame. The benchmark therefore has direct feedthrough, unlike the absolute-acceleration observation of a uniformly base-excited system, for which the direct ground-acceleration term cancels in relative-coordinate dynamics. Define story differences $\delta_1=q_1$, $\delta_2=q_2-q_1$, $\delta_3=q_3-q_2$ and analogous $\dot\delta_i$. Let $\br=(r_1,r_2,r_3)^T$. The equations are
\begin{equation}
\bM\ddot\bq+\bT^T\br=\be_3d(t),\quad
\bT=\begin{bmatrix}1&0&0\\-1&1&0\\0&-1&1\end{bmatrix},\quad
\bM=\operatorname{diag}(1.5,1.25,1.0)\ \mathrm{kg}.\label{eq:structure}
\end{equation}
The nominal stiffnesses are $[65,50,38]$ N/m and damping coefficients $[0.42,0.36,0.28]$ N\,s/m. The observations comprise first-floor displacement and accelerations of all three floors, so $p=4$ and $m=1$. The physical acceleration observation is $-\bM^{-1}\bT^T\br+\bM^{-1}\be_3d$. The input feedthrough column is
\begin{equation}\bH=[0,\ 0,\ 0,\ 1/m_3]^T,\end{equation}
and the displacement channel does not contain the unknown input. Figure~\ref{fig:schematic} summarizes the three-story benchmark, the top-floor unknown force, the measured first-floor displacement, and the three absolute-acceleration channels. In the Bouc--Wen benchmark, only the first story uses the hysteretic restoring law, while stories 2 and 3 remain linear.

\subsection{Linear benchmark and state augmentation}
For the linear shear building, $r_i=k_i\delta_i+c_i\dot\delta_i$, $i=1,2,3$. Joint stiffness--damping identification uses $12$ augmented states,
\begin{equation}\bx_{\mathrm{lin}}=[\bq^T,\ \dot\bq^T,\ \bm\eta_k^T,\ \bm\eta_c^T]^T,\end{equation}
where $k_i=k_{0i}e^{\eta_{k_i}}$ and $c_i=c_{0i}e^{\eta_{c_i}}$ enforce positivity. The physical dynamics are linear for fixed parameters but the \emph{augmented} transition and acceleration map are nonlinear in the log parameters.

\subsection{Nonlinear first-story Bouc--Wen benchmark}
Only story 1 is hysteretic, using the Bouc--Wen constitutive model \cite{Bouc,Wen}:
\begin{align}
r_1&=k_1\big[(1-a)\delta_1+a z\big]+c_1\dot\delta_1,\\
\dot z&=\dot\delta_1-\beta|\dot\delta_1||z|^{n-1}z-\gamma\dot\delta_1|z|^n,\label{eq:bw}\\
r_i&=k_i\delta_i+c_i\dot\delta_i,\quad i=2,3.
\end{align}
The mixing coefficient $a=0.7$ is held fixed; the unknown shape coefficients have nominal values $\beta_0=22$, $\gamma_0=9$, and $n_0=2$. The $16$-dimensional augmented state is
\begin{equation}\bx_{\mathrm{BW}}=[\bq^T,\ \dot\bq^T,\ z,\ \bm\eta_k^T,\ \bm\eta_c^T,\ \eta_\beta,\eta_\gamma,\eta_n]^T,\end{equation}
with positive parameters obtained by exponentiating their log ratios to nominal values. The hysteretic state $z$ is a dynamic internal variable, not a fixed nuisance coefficient. The choice to hold $a$ fixed limits the scope of this proof of concept; its identifiability is not established. The numerical constitutive law uses displacement and $z$ expressed in metres, with $\beta$ and $\gamma$ represented by their numerical coefficients in that fixed unit convention (their dimensional units are m$^{-n}$ for a given exponent). When $n$ varies, the estimated coefficients are consequently unit-convention dependent; a dimensionless constitutive parameterization is deferred. The logarithmic bounds enforce positivity but do not guarantee all Bouc--Wen admissibility conditions.

\subsection{Discrete model and numerical data generation}
Let $\ba(\bx)=-\bM^{-1}\bT^T\br$ denote the input-free acceleration and let $\bv_s=\dot\bq$ denote physical velocity (distinct from measurement noise). The adopted velocity-first discrete integration is
\begin{align}
\bv_{s,k+1}&=\bv_{s,k}+\Delta t\,[\ba(\bx_k)+\bM^{-1}\be_3d_k],\\
\bq_{k+1}&=\bq_k+\Delta t\,\bv_{s,k+1},\\
z_{k+1}&=z_k+\Delta t\,\dot z(\bx_k)\quad\text{(hysteretic model only)}.
\end{align}
The log parameters have an identity transition in the estimator, with process noise representing parameter variability. Thus, for either model,
\begin{equation}
\bG=\begin{bmatrix}\Delta t^2\bM^{-1}\be_3\\\Delta t\bM^{-1}\be_3\\\mathbf0\end{bmatrix},\qquad
h(\bx)=\begin{bmatrix}q_1\\\ba(\bx)\end{bmatrix}.
\end{equation}
The lower zero block has six rows for the linear model and ten for the hysteretic model. This choice preserves a known state-independent discrete input matrix, unlike exact zero-order-hold discretization of a parameter-dependent continuous-time state matrix in general. The first-order integration rule is used in both data generation and filtering; the study is a matched discrete-model test rather than a continuous-time integration-convergence study. For numerical evaluation of the hysteretic evolution, $|z|$ in the power terms is floored at $10^{-12}$ in the fixed metre convention. The implemented analytical Jacobian uses the power-law derivative with the floored magnitude, rather than differentiating the floor itself. It is therefore not the exact derivative inside the floor region; the absolute-velocity term is also nonsmooth at zero velocity. The numerical Jacobian test is performed away from these points.

MATLAB generates 401 samples over 16 s at $\Delta t=0.04$ s. For each seed, a Gaussian sequence is band limited by retaining discrete Fourier components between 0.4 and 7 Hz, mean centered, and rescaled to a sample standard deviation of 7 N. Independent Gaussian sensor-noise draws use seed offsets of 10000. The baseline standard deviations are 0.0016 m and 0.12 m/s$^2$ (each acceleration channel); the elevated condition multiplies them by three. Excitation and underlying truth are paired across noise levels and excitation is paired across damage conditions for each seed. True initial physical states and log parameters are zero. Damage is a prescribed 20\% drop in second-story stiffness at 8 s; all other true parameters remain constant. Neither estimator is supplied the true force. The initial estimated parameter ratios are $[1.30,0.85,1.15]$ for stiffness, $[0.80,1.25,0.75]$ for damping and $[1.25,0.80,1.20]$ for the three hysteretic parameters. The initial estimated physical states are zero. Posterior log ratios are clipped to $[-1.5,1.5]$ and $z$ to $[-2,2]$ m; individual sigma points are not clipped, and covariance is not adjusted for clipping. Both filters use the same projection convention.

\begin{figure}[htbp]\centering\studyfigure{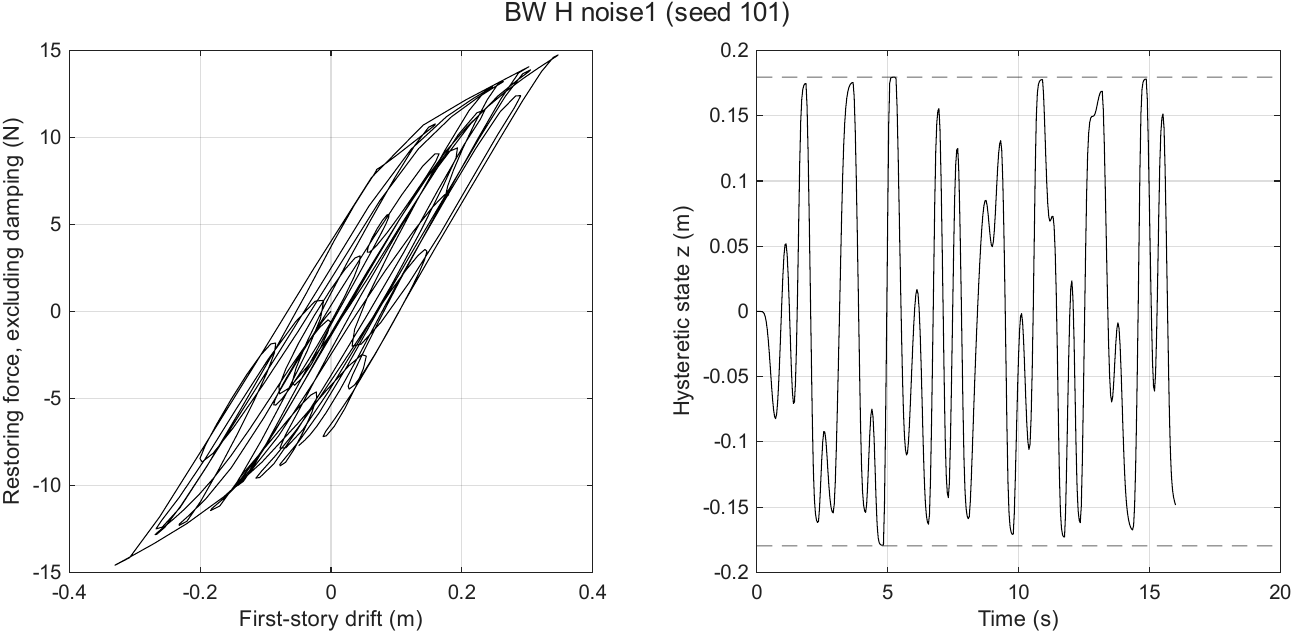}\caption{Undamaged first-story restoring force (excluding viscous damping) and hysteretic state, seed 101. Dashed horizontal lines indicate nominal saturation levels.}\label{fig:hystH}\end{figure}

\begin{figure}[htbp]\centering\studyfigure{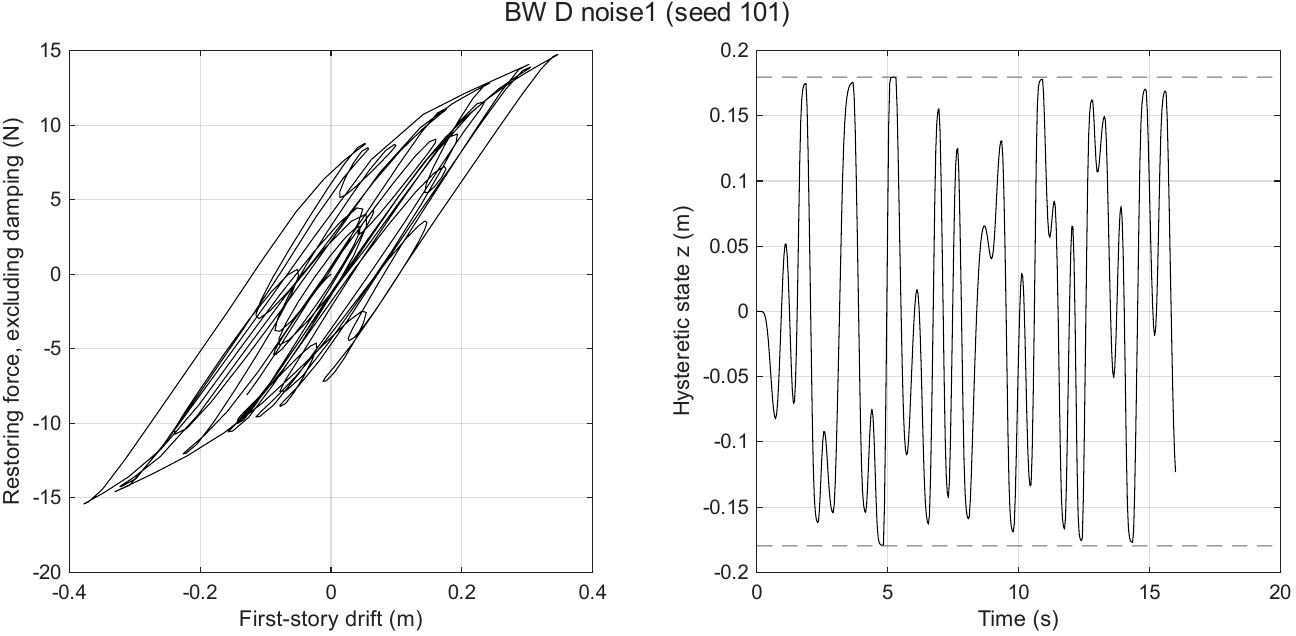}\caption{Corresponding hysteretic response with second-story stiffness loss at 8 s, seed 101.}\label{fig:hystD}\end{figure}

Figures~\ref{fig:hystH} and \ref{fig:hystD} show the first-story nonviscous restoring-force loops and internal-state histories for seed 101. The nominal saturation magnitude is $(\beta_0+\gamma_0)^{-1/n_0}=0.1796$ m. Repeated excursions toward this magnitude and distinct loading/unloading paths demonstrate hysteretic activation. The noise levels share the same truth, so separate hysteresis plots are unnecessary. Small saturation overshoots in some generated records are consistent with the low-order integration and are not evidence of exact continuous-time behavior.

\subsection{Covariance settings, tuning and evaluation metrics}
The baseline physical-state process covariance is diagonal, with entries $10^{-9}q_{\rm phys}$ for displacement, $2\times10^{-7}q_{\rm phys}$ for velocity and $10^{-7}q_{\rm phys}$ for $z$ when present. The log-parameter covariance blocks have diagonal entries $q_k,q_c,q_{\rm BW}$. The initial physical-state covariance entries are $5\times10^{-5}$, $0.003$ and $0.01$, respectively, and the initial log-parameter covariance blocks have diagonal entries $p_k,p_c,p_{\rm BW}$. The measurement covariance equals the baseline diagonal sensor variance multiplied by 1 or 9, matching the simulated noise variance in each condition. These covariances are filter design settings; no stochastic process perturbation is added to the simulated truth except for the prescribed damage. The baseline candidate has $q_{\rm phys}=0.30$, $q_k=q_c=q_{\rm BW}=2\times10^{-6}$ and $p_k=p_c=p_{\rm BW}=0.16$. The finite search varies each parameter-process variance individually and all jointly to $10^{-6}$ or $10^{-5}$, the physical multiplier to 0.10 or 1.0, and the initial parameter variances jointly to 0.10 or 0.30. This gives 13 candidates (11 distinct for the linear model). The UT uses $\beta_{\rm UT}=2$, $\kappa=0$, and initially $\alpha=0.70$. The spread is subsequently refined over $\{0.35,0.50,0.70,1.00\}$ with the selected covariances held fixed. This is a sequential finite search, not global optimization.

Training uses seeds 31 and 32 for both healthy and damaged records, independently for each estimator, structural model and noise level. The held-out seeds 101--104 are not used for selection. For a time window $T$ and $n_\theta$ estimated parameters, define
\begin{equation}
e_\theta(T)=\sqrt{\frac{1}{n_\theta |T|}\sum_{i=1}^{n_\theta}\sum_{k\in T}(e^{\hat\eta_{i,k}}-e^{\eta_{i,k}})^2}.
\end{equation}
This is an RMSE normalized by the nominal parameter, not by the instantaneous true value. Family-specific and individual errors restrict the sum to the appropriate parameters. For each displacement or velocity channel $j$, the response-normalized error is $e_j=\sqrt{\sum_{k\in T}(\hat x_{j,k}-x_{j,k})^2/\sum_{k\in T}x_{j,k}^2}$, with a numerical floor on the response RMS. The combined motion error is $e_m=\sqrt{\sum_{j=1}^6 e_j^2/6}$ over 8--16 s; the hysteretic-state error is evaluated separately. The training objective is
\begin{equation}
\mathcal J=0.55e_\theta([12,16])+0.30e_\theta([8,16])+0.15e_m.
\end{equation}
The weights are empirical and emphasize parameter identification; the late window overlaps the longer window. Candidate scores average the four training records, with any failed evaluation disqualifying the candidate. The search comprised 384 covariance and 64 spread evaluations, all successful. The SVD relative threshold is $10^{-10}$, the cancellation tolerance $10^{-8}$, and the covariance eigenvalue floor scale $10^{-12}$. The Jacobian and UT covariance-repair routines differ slightly in their reconstruction and indefiniteness thresholds; timings reflect these implementations.
\begin{table}[htbp]
\centering
\caption{Selected configurations and mean training objective. Candidate IDs refer to the finite search; the selected covariance values are listed explicitly for reproducibility. Bouc--Wen covariance entries are unused in the LIN model. Here $R$-scale denotes the multiplicative factor applied to the simulated baseline sensor variance (1 for baseline noise, 9 for elevated noise in the filter design settings).}
\label{tab:tuning}
\scriptsize
\resizebox{\textwidth}{!}{%
\begin{tabular}{lllrrrrrrrrrrr}
\toprule
Model & Noise & Method & ID & $q_{\rm phys}$ & $q_k$ & $q_c$ & $q_{\rm BW}$ & $R$-scale & $p_k$ & $p_c$ & $p_{\rm BW}$ & $\alpha$ & Score\\
\midrule
LIN & 1 & J  & 13 & 0.30 & $2\times10^{-6}$ & $2\times10^{-6}$ & $2\times10^{-6}$ & 1 & 0.30 & 0.30 & 0.30 & --   & 0.022326\\
LIN & 1 & UT & 3  & 0.30 & $1\times10^{-5}$ & $2\times10^{-6}$ & $2\times10^{-6}$ & 1 & 0.16 & 0.16 & 0.16 & 1.00 & 0.021683\\
LIN & 3 & J  & 3  & 0.30 & $1\times10^{-5}$ & $2\times10^{-6}$ & $2\times10^{-6}$ & 9 & 0.16 & 0.16 & 0.16 & --   & 0.042460\\
LIN & 3 & UT & 3  & 0.30 & $1\times10^{-5}$ & $2\times10^{-6}$ & $2\times10^{-6}$ & 9 & 0.16 & 0.16 & 0.16 & 0.35 & 0.041759\\
BW  & 1 & J  & 9  & 0.30 & $1\times10^{-5}$ & $1\times10^{-5}$ & $1\times10^{-5}$ & 1 & 0.16 & 0.16 & 0.16 & --   & 0.048875\\
BW  & 1 & UT & 9  & 0.30 & $1\times10^{-5}$ & $1\times10^{-5}$ & $1\times10^{-5}$ & 1 & 0.16 & 0.16 & 0.16 & 1.00 & 0.040180\\
BW  & 3 & J  & 3  & 0.30 & $1\times10^{-5}$ & $2\times10^{-6}$ & $2\times10^{-6}$ & 9 & 0.16 & 0.16 & 0.16 & --   & 0.085440\\
BW  & 3 & UT & 3  & 0.30 & $1\times10^{-5}$ & $2\times10^{-6}$ & $2\times10^{-6}$ & 9 & 0.16 & 0.16 & 0.16 & 0.70 & 0.071489\\
\bottomrule
\end{tabular}%
}
\end{table}
\section{Numerical verification and comparative results}
\subsection{Verification of the estimator}
The analytical transition and measurement Jacobians are compared with central differences ($10^{-6}$ perturbation) at a representative nonzero state for each benchmark. Maximum discrepancies are respectively $1.117\times10^{-11}$ and $1.996\times10^{-10}$ for the linear mechanical model, and $1.965\times10^{-11}$ and $5.199\times10^{-10}$ for the hysteretic model. A separate three-state affine test compares the UT recursion against the analytical linear input-rejection recursion and Joseph covariance update, requiring state and covariance differences below $10^{-8}$ and gain cancellation below $10^{-10}$. The current observation is also perturbed along the direct-feedthrough column to test input invariance of the current correction. All checks pass. This is a one-step affine verification, not a proof of nonlinear statistical unbiasedness.

All 64 held-out evaluations are successful. The logged prediction and gain cancellation residuals are zero, the minimum retained projected measurement rank is three, and all logged minimum posterior eigenvalues are positive. No posterior boundary-hit steps or UT covariance regularizations are recorded. These diagnostics do not guarantee calibrated uncertainty or that all sigma points satisfy the parameter bounds. The summary statistics below are arithmetic means of per-realization errors, not RMSEs pooled across the realizations.
\subsection{Parameter and motion reconstruction}
\begin{table}[htbp]\centering\small\caption{Mean final parameter RMSE (12--16 s), as percent of nominal values, and mean motion NRMSE (8--16 s), as percent of response RMS. Four held-out seeds per condition. J denotes Jacobian NRIRE.}\label{tab:results}
\begin{tabular}{llrrrrrr}\toprule Model & Noise/condition & \multicolumn{2}{c}{Joint} & \multicolumn{2}{c}{Stiffness} & \multicolumn{2}{c}{Motion}\\
& & J & UT & J & UT & J & UT\\\midrule
LIN & 1/H & 1.337 & 1.494 & 0.347 & 0.605 & 0.704 & 0.775\\
LIN & 1/D & 2.682 & 2.546 & 0.362 & 0.576 & 2.274 & 1.489\\
LIN & 3/H & 3.953 & 3.798 & 0.845 & 0.847 & 2.055 & 2.059\\
LIN & 3/D & 3.556 & 3.546 & 0.822 & 0.821 & 3.290 & 3.293\\
BW & 1/H & 4.015 & 5.315 & 0.608 & 0.597 & 1.268 & 1.290\\
BW & 1/D & 7.251 & 6.553 & 0.757 & 0.743 & 2.112 & 2.134\\
BW & 3/H & 9.750 & 9.741 & 0.819 & 0.811 & 3.316 & 3.370\\
BW & 3/D & 13.025 & 10.696 & 1.231 & 1.170 & 4.206 & 4.250\\
\bottomrule\end{tabular}\end{table}
\begin{table}[htbp]\centering\small\caption{Mean final damping and hysteretic parameter RMSE (percent of nominal parameters). H and D denote healthy and damaged.}\label{tab:families}\begin{tabular}{llrrrr}\toprule Model & Noise/condition & \multicolumn{2}{c}{Damping} & \multicolumn{2}{c}{Hysteretic}\\ & & J & UT & J & UT\\\midrule
LIN & 1/H & 1.857 & 2.024 & -- & --\\
LIN & 1/D & 3.772 & 3.552 & -- & --\\
LIN & 3/H & 5.516 & 5.299 & -- & --\\
LIN & 3/D & 4.955 & 4.942 & -- & --\\
BW & 1/H & 2.657 & 3.738 & 6.287 & 7.983\\
BW & 1/D & 3.959 & 4.901 & 11.629 & 10.065\\
BW & 3/H & 5.914 & 7.238 & 15.655 & 14.637\\
BW & 3/D & 6.075 & 7.174 & 21.592 & 16.918\\
\bottomrule\end{tabular}\end{table}
Tables~\ref{tab:results} and \ref{tab:families} show comparable stiffness estimation across all settings and slower damping and hysteretic identification. In the damaged hysteretic system at elevated noise, the joint final error decreases from 13.025\% to 10.696\%, approximately 17.9\% relative to the Jacobian error; the hysteretic-family error decreases from 21.592\% to 16.918\%. Conversely, the Jacobian method has lower joint error in the undamaged hysteretic baseline-noise condition (4.015\% versus 5.315\%). Both methods select identical covariances in three of four model/noise combinations, including both hysteretic cases. Motion reconstruction is broadly comparable. The eight parameter-history plots show the same preselected held-out seed 101 in each case; they illustrate individual trajectories rather than ensemble averages. In the damaged cases, both estimators track the second-story stiffness loss, while other parameters may exhibit transient deviations despite their unchanged true values.
\begin{figure}[p]
\centering
\begin{minipage}{0.91\linewidth}\centering\studyfigure{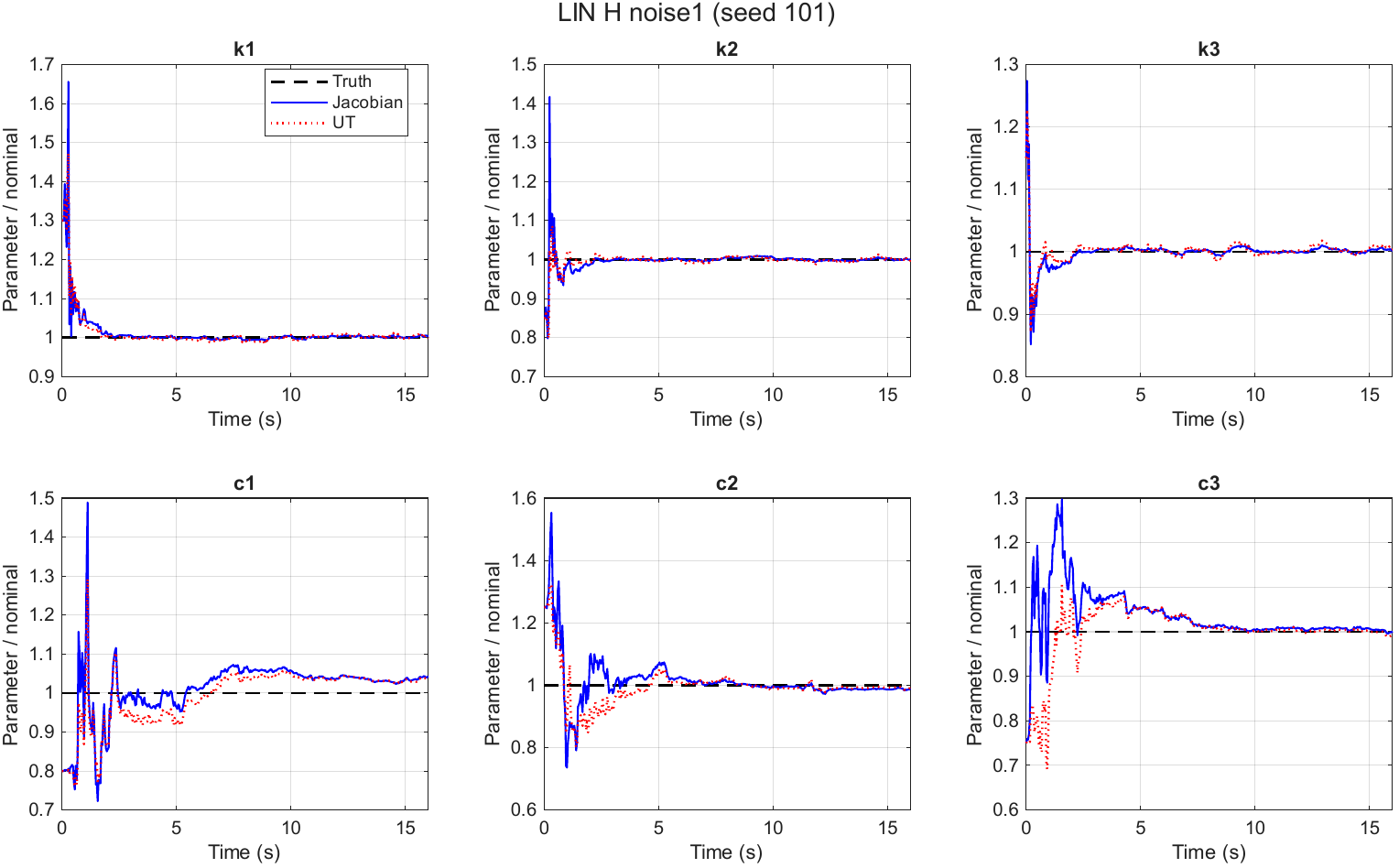}\end{minipage}\caption{Normalized parameter trajectories for the undamaged linear shear building, noise standard deviation multiplier 1, seed 101.}\label{fig:LIN-H-noise1}
\par\medskip
\begin{minipage}{0.91\linewidth}\centering\studyfigure{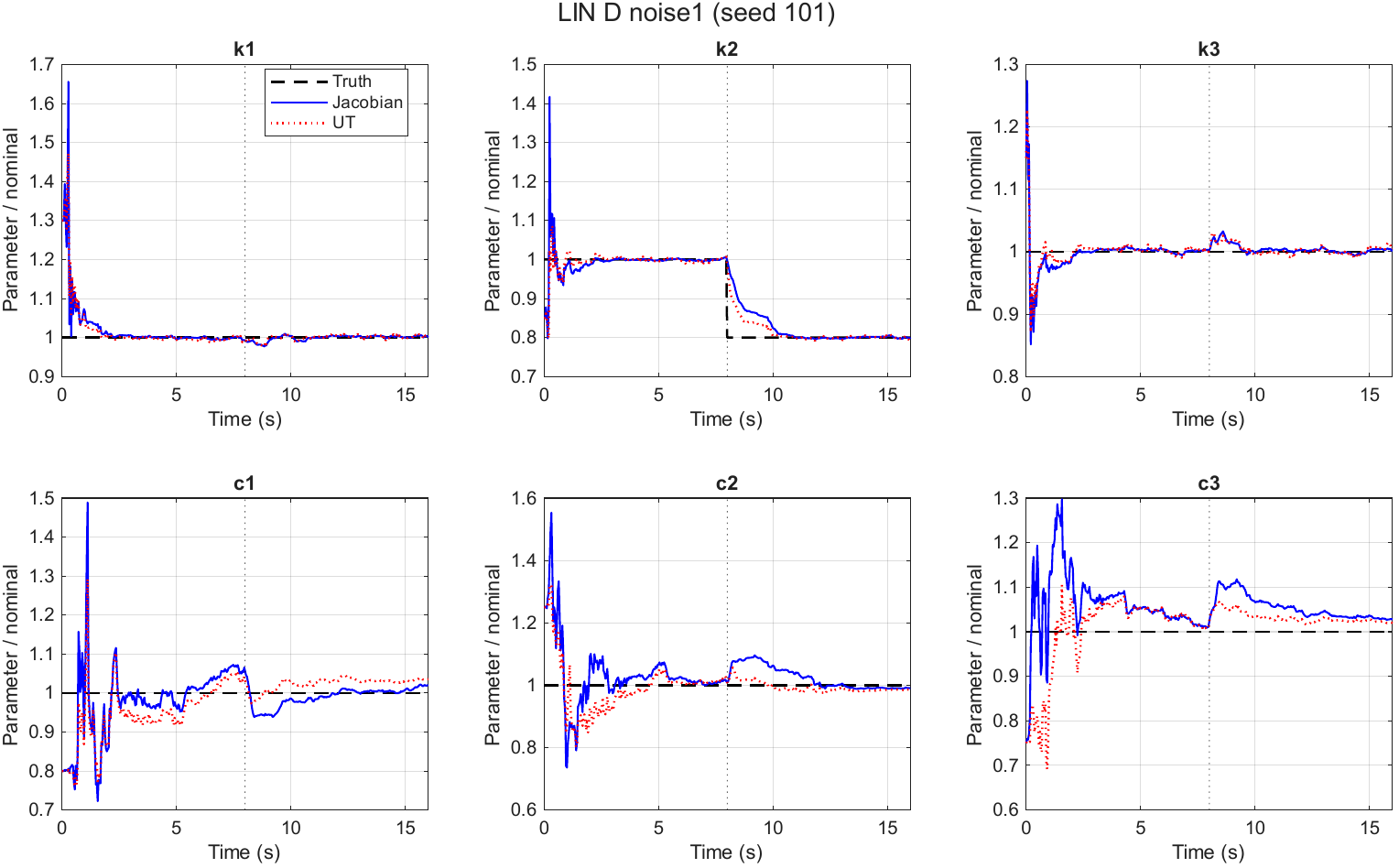}\end{minipage}\caption{Normalized parameter trajectories for the damaged linear shear building, noise standard deviation multiplier 1, seed 101. Dotted vertical line marks the stiffness loss at 8 s.}\label{fig:LIN-D-noise1}
\end{figure}
\begin{figure}[p]
\centering
\begin{minipage}{0.91\linewidth}\centering\studyfigure{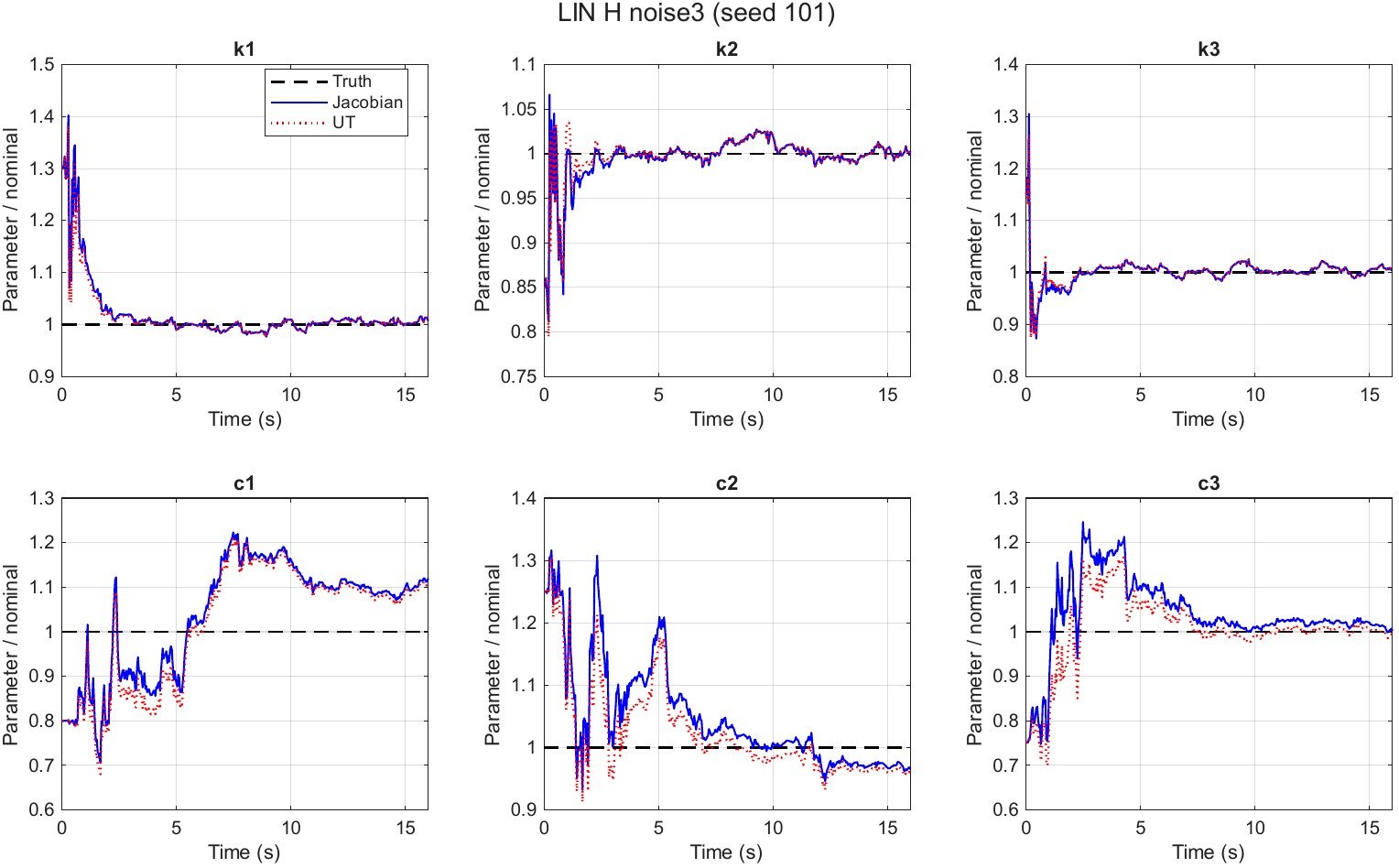}\end{minipage}\caption{Normalized parameter trajectories for the undamaged linear shear building, noise standard deviation multiplier 3, seed 101.}\label{fig:LIN-H-noise3}
\par\medskip
\begin{minipage}{0.91\linewidth}\centering\studyfigure{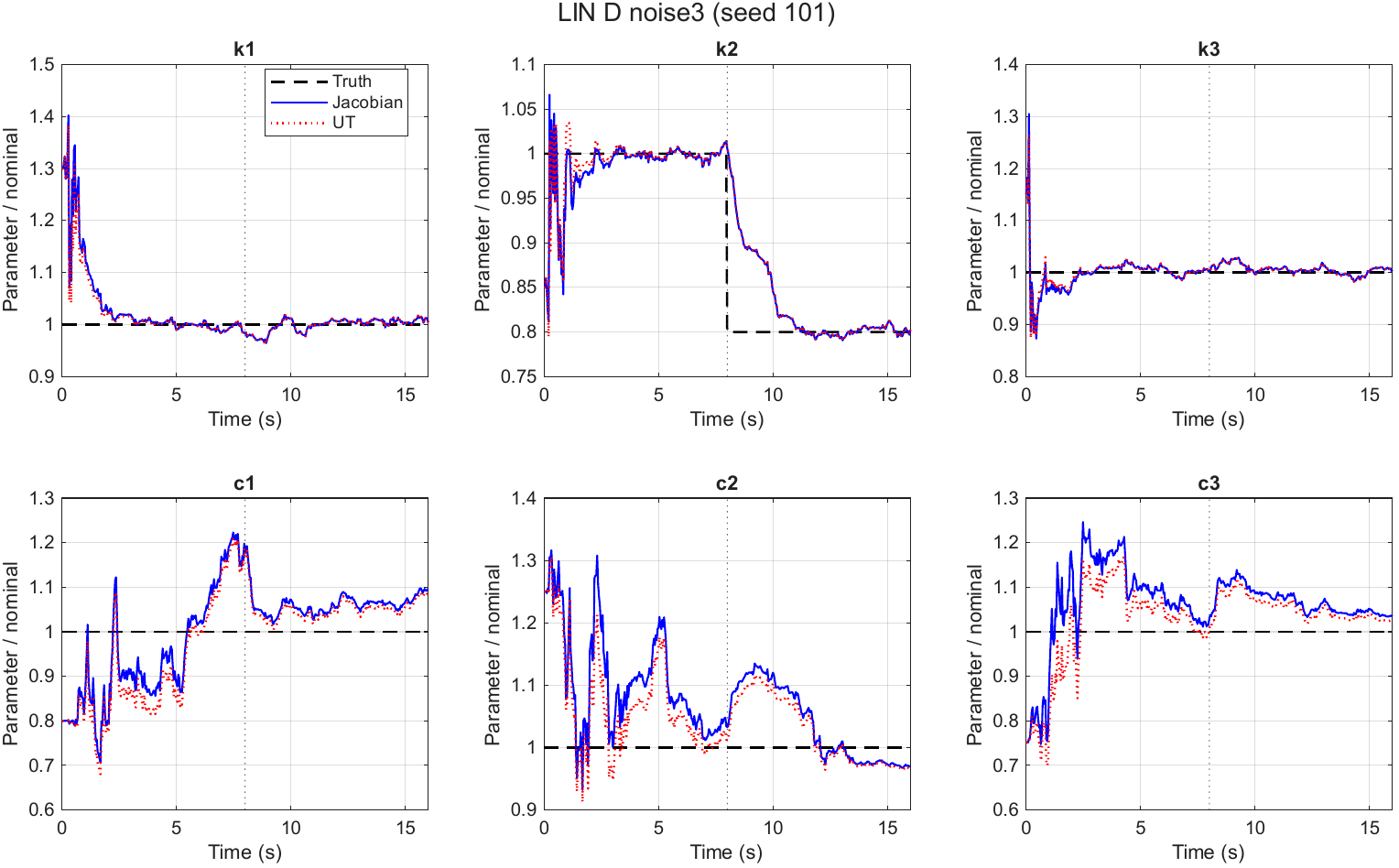}\end{minipage}\caption{Normalized parameter trajectories for the damaged linear shear building, noise standard deviation multiplier 3, seed 101. Dotted vertical line marks the stiffness loss at 8 s.}\label{fig:LIN-D-noise3}
\end{figure}
\begin{figure}[htbp]\centering\studyfigure{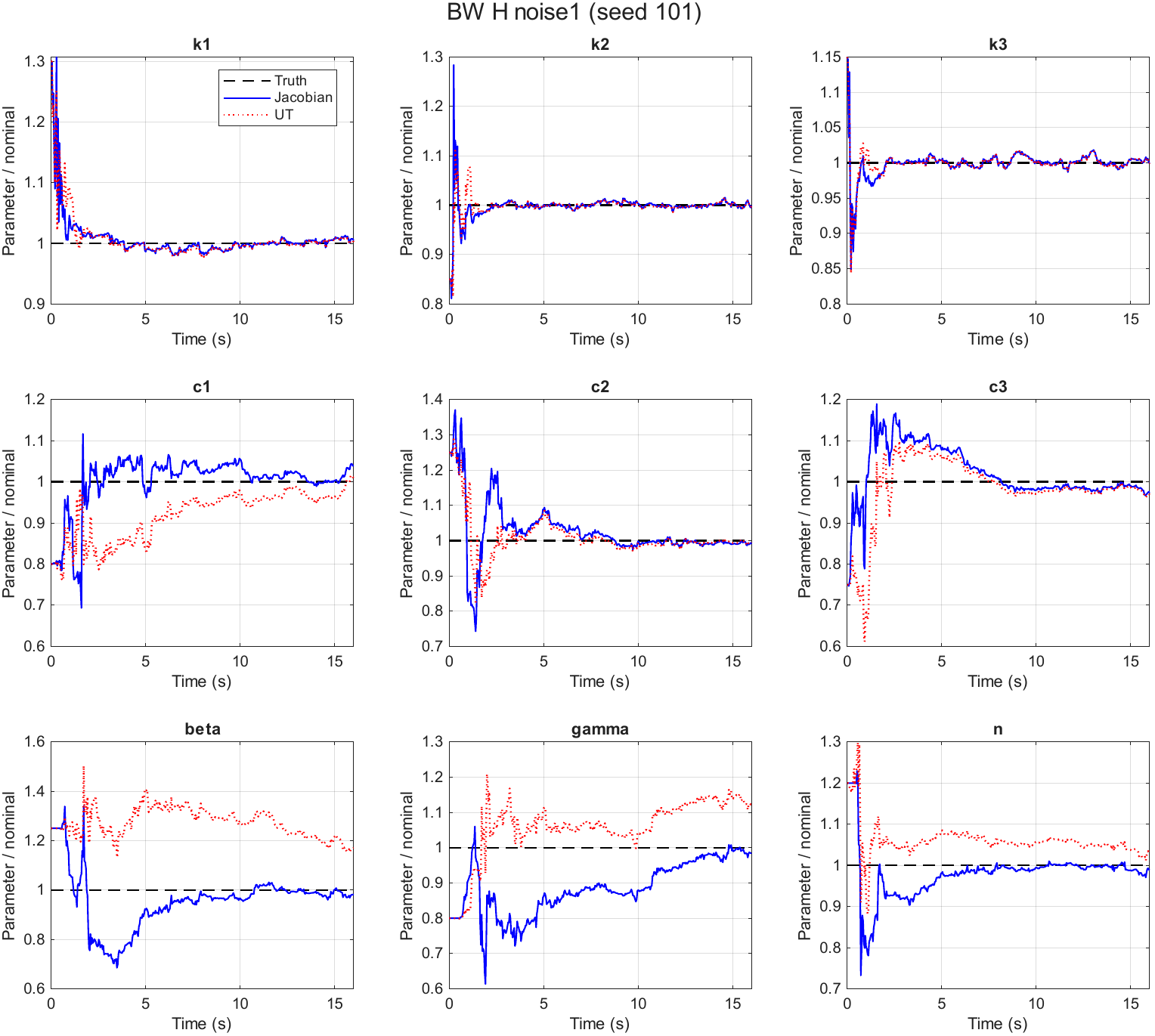}\caption{Normalized parameter trajectories for the undamaged shear building with first-story Bouc--Wen hysteresis, noise standard deviation multiplier 1, seed 101.}\label{fig:BW-H-noise1}\end{figure}
\begin{figure}[htbp]\centering\studyfigure{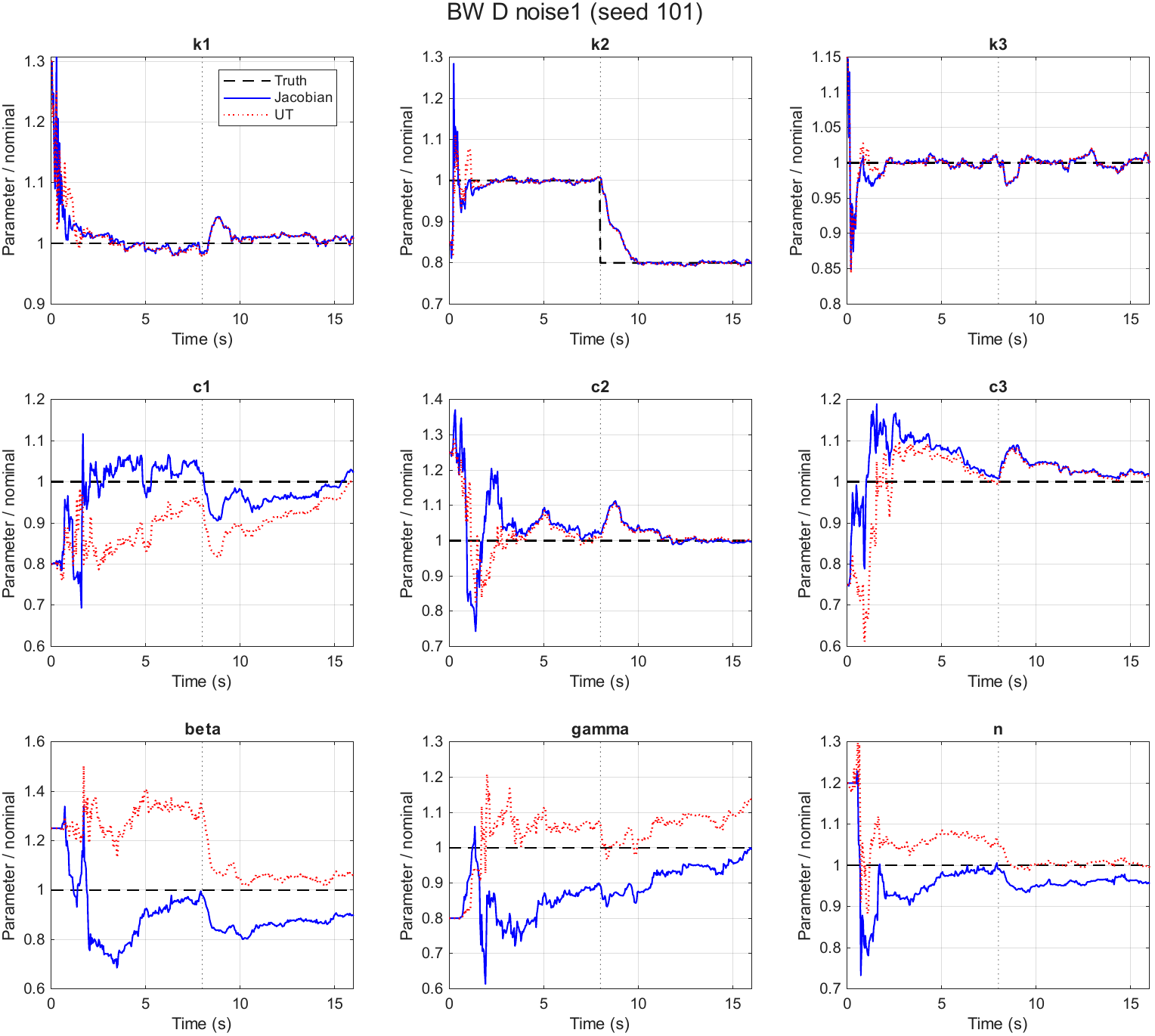}\caption{Normalized parameter trajectories for the damaged shear building with first-story Bouc--Wen hysteresis, noise standard deviation multiplier 1, seed 101. Dotted vertical line marks the stiffness loss at 8 s.}\label{fig:BW-D-noise1}\end{figure}
\begin{figure}[htbp]\centering\studyfigure{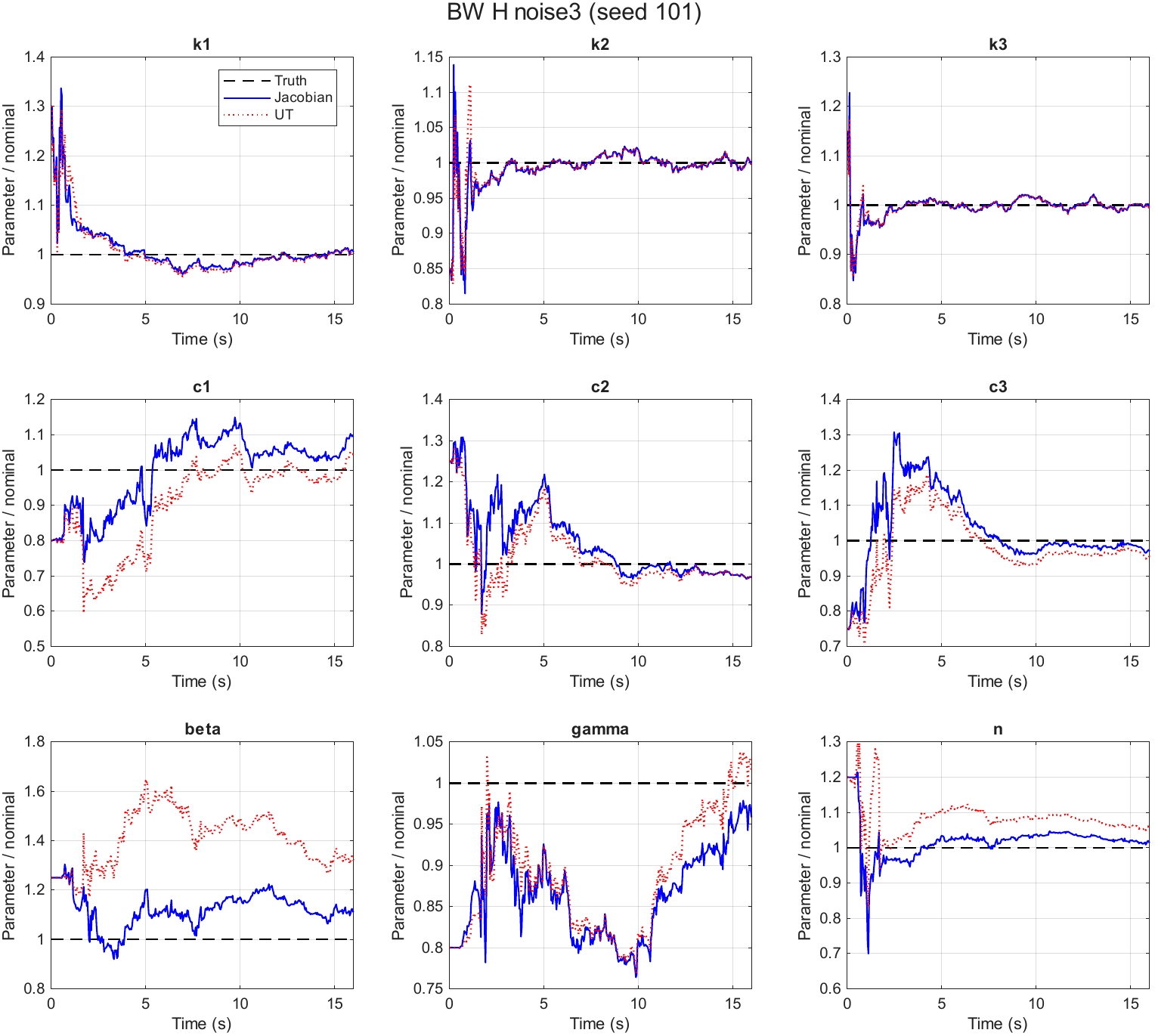}\caption{Normalized parameter trajectories for the undamaged shear building with first-story Bouc--Wen hysteresis, noise standard deviation multiplier 3, seed 101.}\label{fig:BW-H-noise3}\end{figure}
\begin{figure}[htbp]\centering\studyfigure{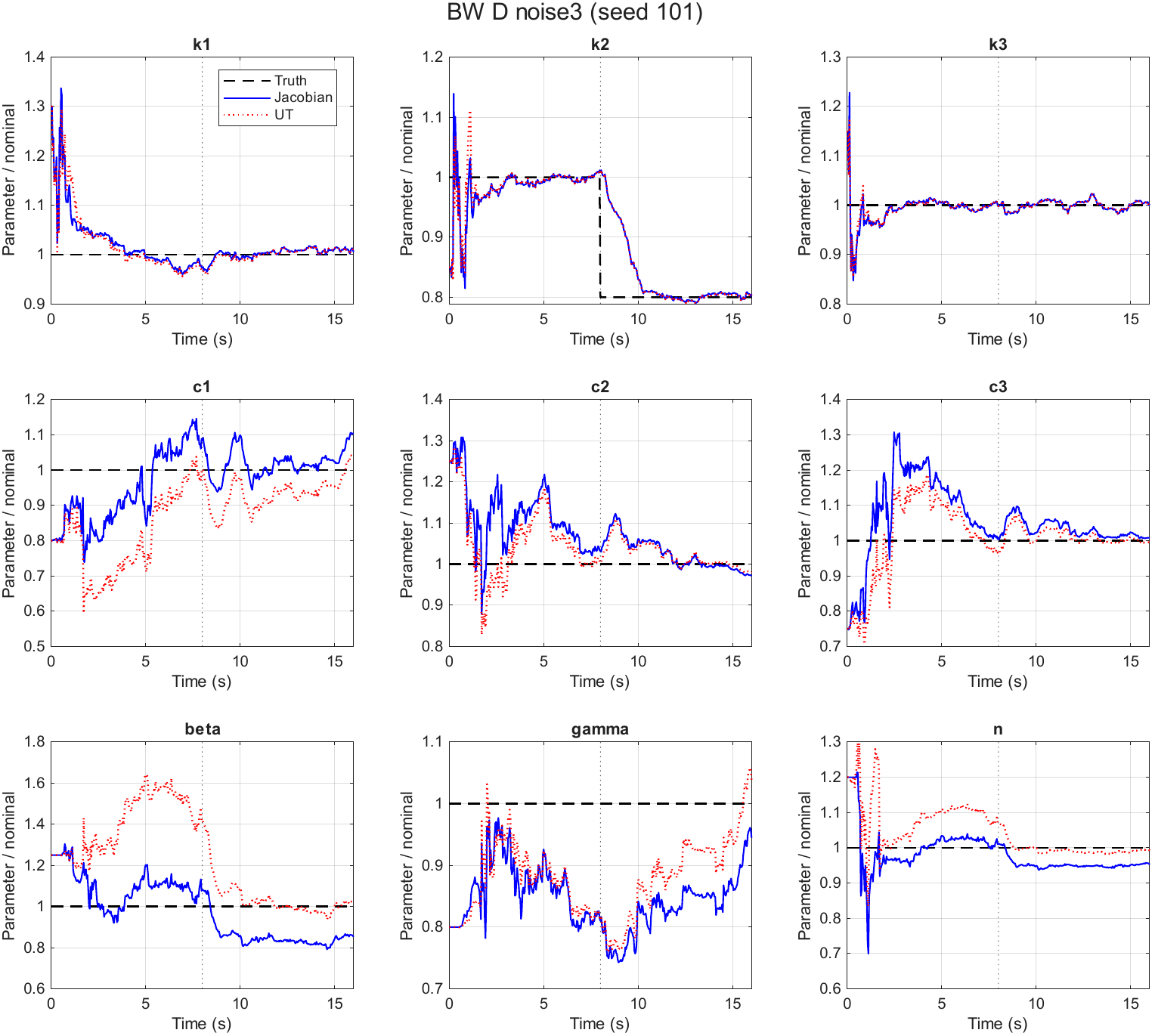}\caption{Normalized parameter trajectories for the damaged shear building with first-story Bouc--Wen hysteresis, noise standard deviation multiplier 3, seed 101. Dotted vertical line marks the stiffness loss at 8 s.}\label{fig:BW-D-noise3}\end{figure}
\clearpage\subsection{Individual hysteretic parameters and sensitivity}
\begin{table}[htbp]\centering\small\caption{Mean individual hysteretic parameter final RMSE (percent nominal).}\label{tab:bwindividual}\begin{tabular}{lrrrrrr}\toprule Noise/condition & \multicolumn{2}{c}{$\beta$} & \multicolumn{2}{c}{$\gamma$} & \multicolumn{2}{c}{$n$}\\ & J & UT & J & UT & J & UT\\\midrule
1/H & 6.219 & 8.107 & 8.418 & 9.999 & 2.289 & 2.254\\
1/D & 9.970 & 5.467 & 15.860 & 16.260 & 3.329 & 1.596\\
3/H & 17.930 & 15.455 & 18.753 & 15.154 & 5.467 & 4.197\\
3/D & 15.229 & 5.840 & 30.449 & 28.121 & 4.905 & 1.859\\
\bottomrule\end{tabular}\end{table}
The individual errors in Table~\ref{tab:bwindividual} show that the improvement in the damaged high-noise hysteretic case is particularly pronounced for $\beta$ and $n$, whereas $\gamma$ remains difficult to estimate. The data do not establish the cause of this difficulty; parameter coupling and practical identifiability are possible explanations.

Sensitivity is evaluated on the four held-out seeds without retuning. Each method's own selected parameter-process covariance blocks are jointly multiplied by 0.3, 1 and 3, with all other settings fixed. The UT spread is also varied over the four training-grid values at its selected covariance. All 320 sensitivity evaluations complete successfully. Increasing the parameter-process covariance improves final identification in both damaged hysteretic cases, but relative ranking depends on the multiplier. For example, under baseline noise at multiplier 3, the Jacobian and UT errors are 4.984\% and 5.717\%, respectively; at multiplier 1 they are 7.251\% and 6.553\%. The linear benchmark is less sensitive to UT spread than the hysteretic benchmark over the examined settings. These are local sensitivity tests and must not be interpreted as evidence of global robustness.
\begin{figure}[htbp]\centering\studyfigure{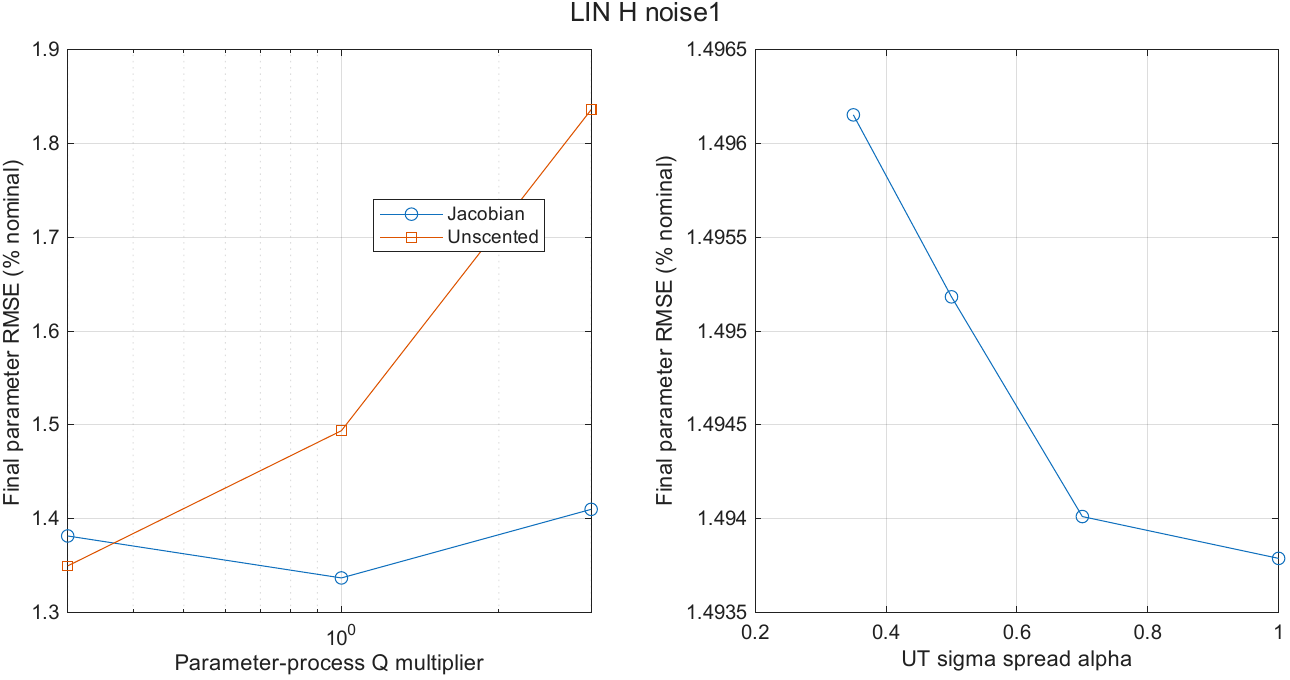}\caption{Final parameter RMSE sensitivity for the undamaged linear benchmark, noise multiplier 1. Mean over four held-out seeds. Left: process covariance multiplier relative to each method's tuned setting; right: UT spread at its tuned covariance.}\label{fig:sens-LIN-H-noise1}\end{figure}
\begin{figure}[htbp]\centering\studyfigure{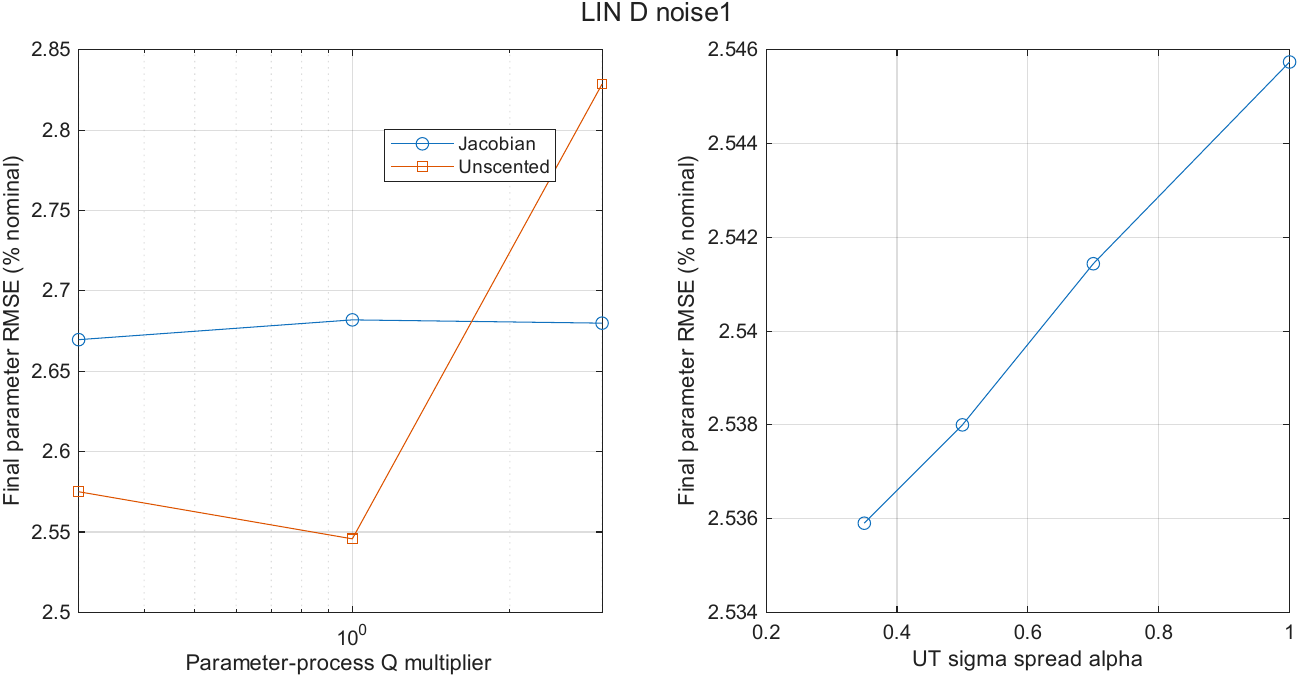}\caption{Final parameter RMSE sensitivity for the damaged linear benchmark, noise multiplier 1. Mean over four held-out seeds. Left: process covariance multiplier relative to each method's tuned setting; right: UT spread at its tuned covariance.}\label{fig:sens-LIN-D-noise1}\end{figure}
\begin{figure}[htbp]\centering\studyfigure{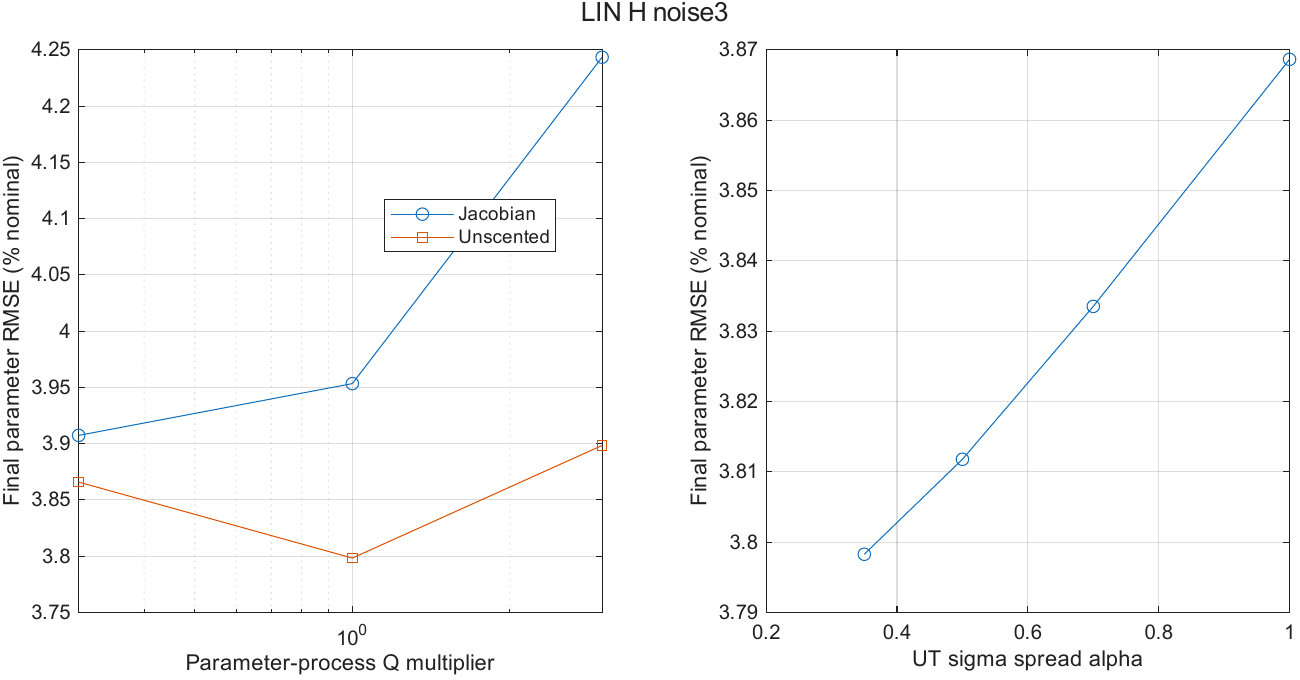}\caption{Final parameter RMSE sensitivity for the undamaged linear benchmark, noise multiplier 3. Mean over four held-out seeds. Left: process covariance multiplier relative to each method's tuned setting; right: UT spread at its tuned covariance.}\label{fig:sens-LIN-H-noise3}\end{figure}
\begin{figure}[htbp]\centering\studyfigure{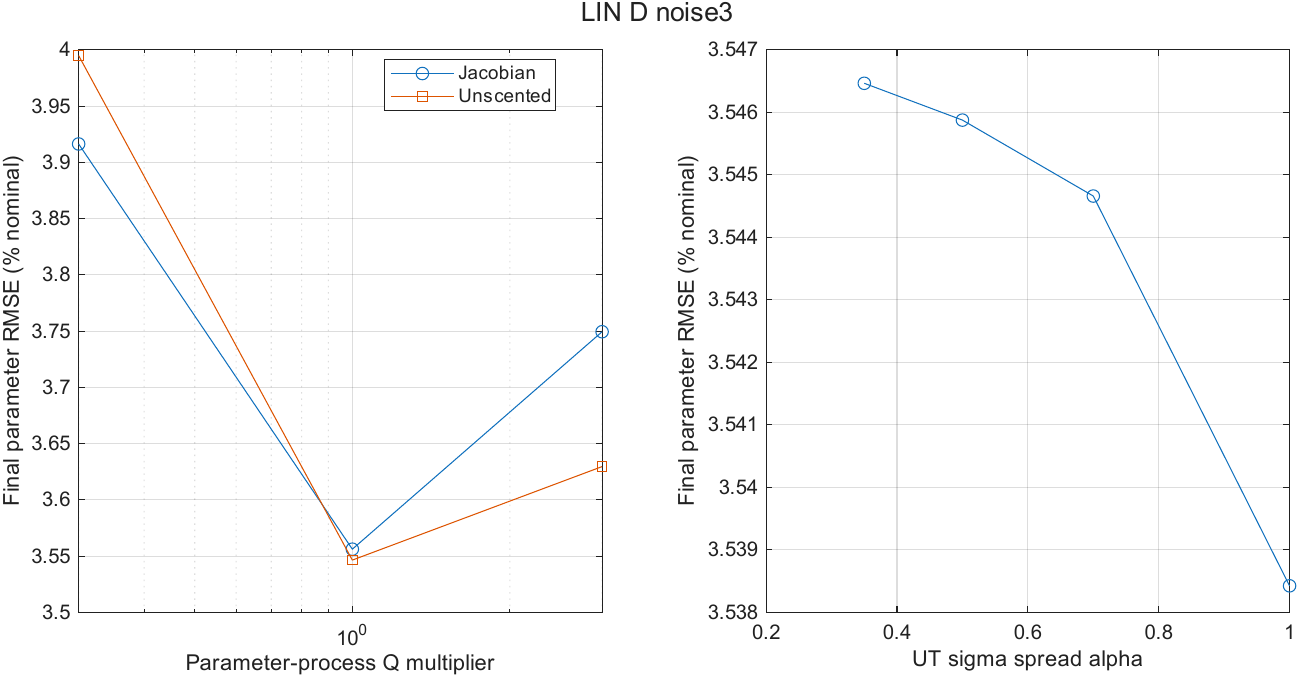}\caption{Final parameter RMSE sensitivity for the damaged linear benchmark, noise multiplier 3. Mean over four held-out seeds. Left: process covariance multiplier relative to each method's tuned setting; right: UT spread at its tuned covariance.}\label{fig:sens-LIN-D-noise3}\end{figure}
\begin{figure}[htbp]\centering\studyfigure{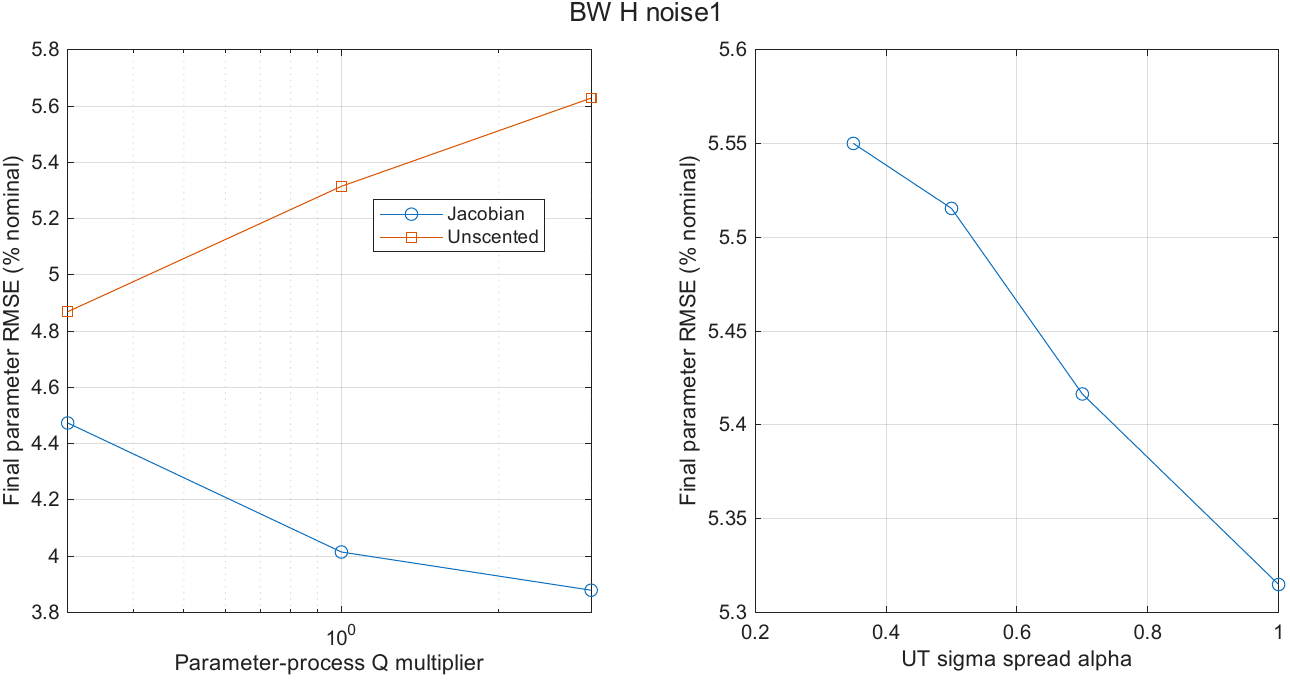}\caption{Final parameter RMSE sensitivity for the undamaged Bouc--Wen benchmark, noise multiplier 1. Mean over four held-out seeds. Left: process covariance multiplier relative to each method's tuned setting; right: UT spread at its tuned covariance.}\label{fig:sens-BW-H-noise1}\end{figure}
\begin{figure}[htbp]\centering\studyfigure{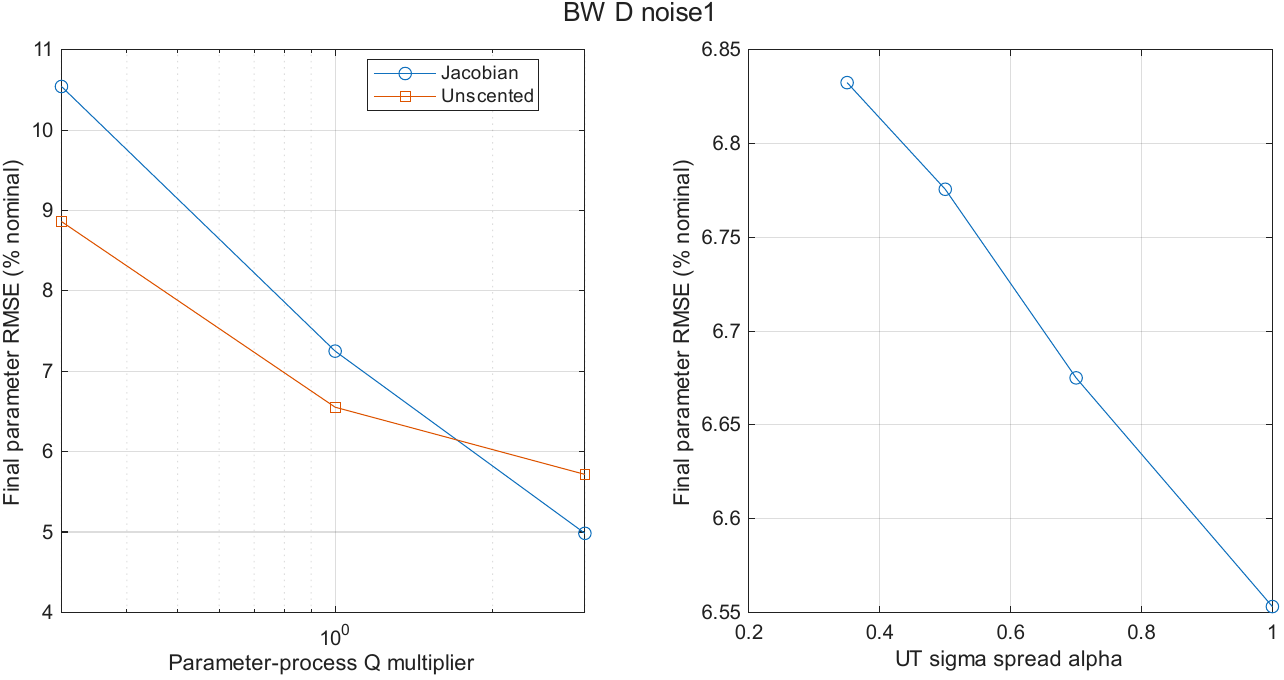}\caption{Final parameter RMSE sensitivity for the damaged Bouc--Wen benchmark, noise multiplier 1. Mean over four held-out seeds. Left: process covariance multiplier relative to each method's tuned setting; right: UT spread at its tuned covariance.}\label{fig:sens-BW-D-noise1}\end{figure}
\begin{figure}[htbp]\centering\studyfigure{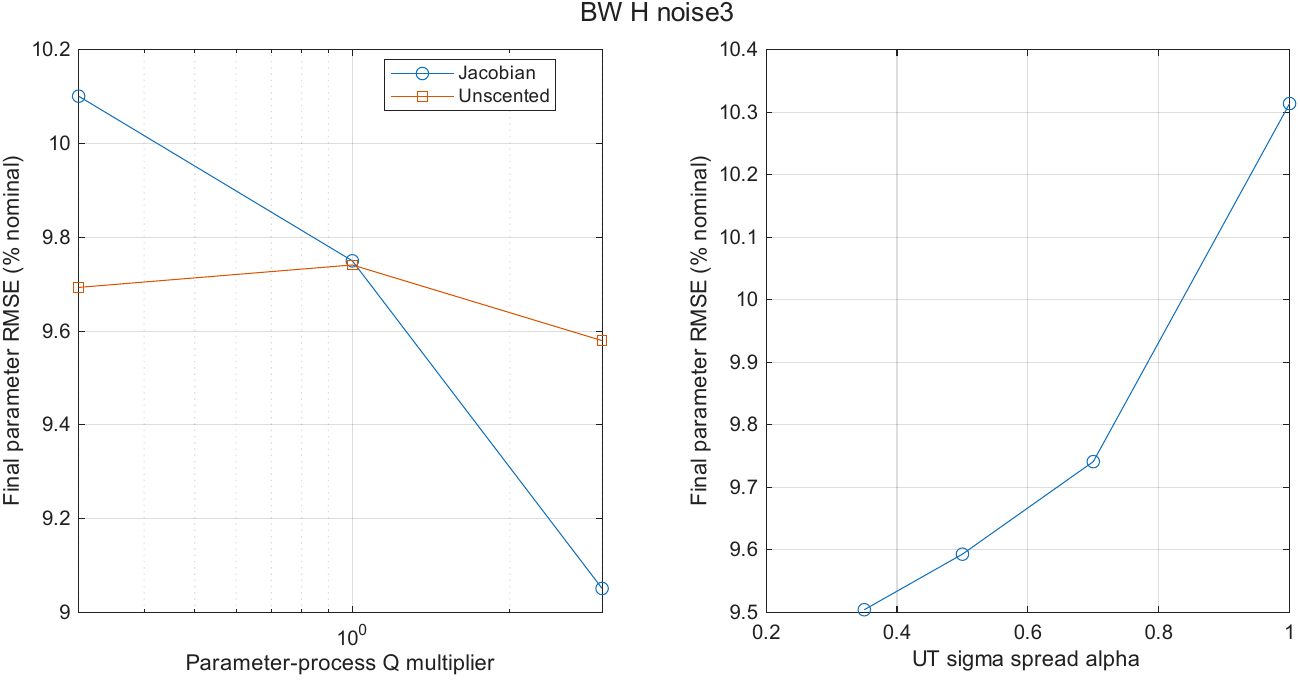}\caption{Final parameter RMSE sensitivity for the undamaged Bouc--Wen benchmark, noise multiplier 3. Mean over four held-out seeds. Left: process covariance multiplier relative to each method's tuned setting; right: UT spread at its tuned covariance.}\label{fig:sens-BW-H-noise3}\end{figure}
\begin{figure}[htbp]\centering\studyfigure{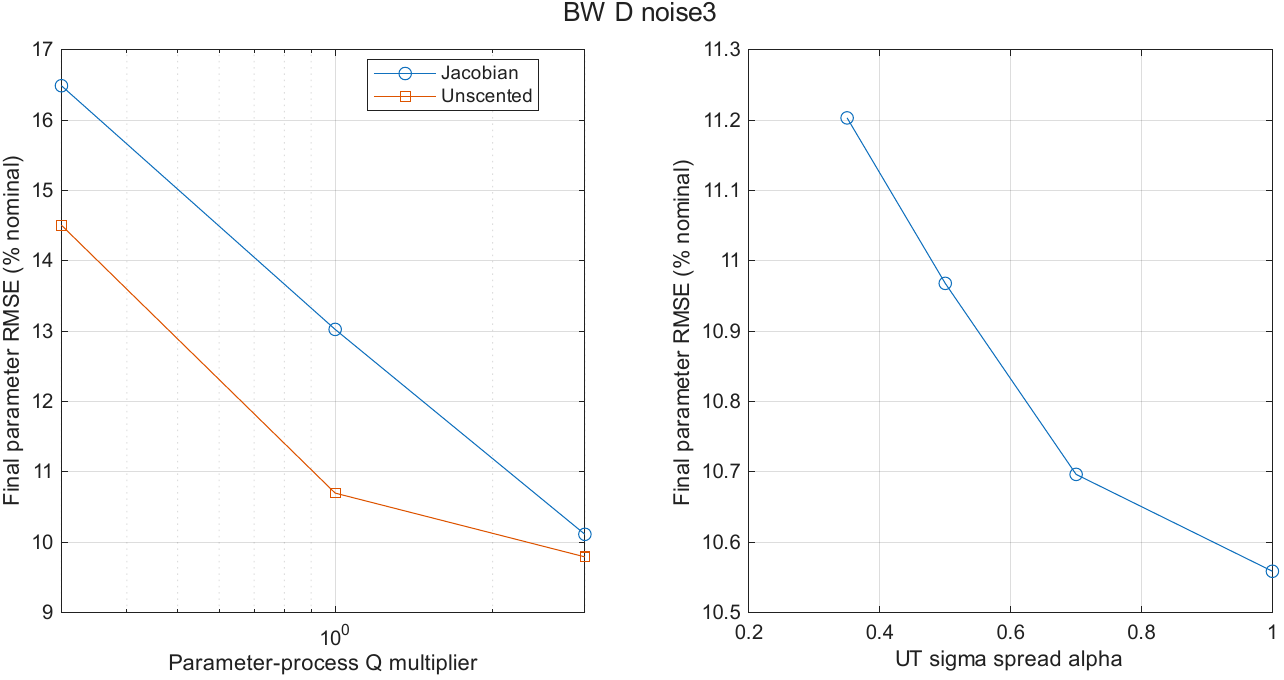}\caption{Final parameter RMSE sensitivity for the damaged Bouc--Wen benchmark, noise multiplier 3. Mean over four held-out seeds. Left: process covariance multiplier relative to each method's tuned setting; right: UT spread at its tuned covariance.}\label{fig:sens-BW-D-noise3}\end{figure}
\clearpage
\subsection{Computational cost and limitations}
Mean MATLAB estimator runtime for a 16-s record is 0.1213 s (Jacobian) and 0.3624 s (UT) for the linear mechanical model, and 0.1390 s and 0.4687 s for the hysteretic model. The observed UT-to-Jacobian ratios are approximately 2.99 and 3.37. These are implementation-specific timings, excluding loading and plotting, not asymptotic complexity or hardware-independent performance claims. The machine and MATLAB version were not recorded in the supplied results. The limited held-out ensemble, known sensor-noise covariance, matched low-order discretization, fixed mixing parameter, and restricted parameterization constrain generalization. The earlier NRIRE paper reports separate laboratory evidence for the Jacobian formulation \cite{MasanesJEM}; no new comparative experimental validation is claimed here. The proposed recursion retains the original covariance approximation, with the relevant noise-channel separation in this benchmark discussed in Appendix~\ref{app:correlation}. Exact algebraic input rejection does not establish nonlinear unbiasedness, observability, or globally optimal nonlinear estimation.
\section{Conclusions}
An unscented realization of NRIRE has been developed using two sigma-point transformations and a projected minimum-variance linear correction, without a force evolution model or an explicit unknown-force estimate. The algebraic identities $\bL\bH=\bG$ and $\bK\bH=0$ are preserved, and affine-map equivalence is verified under matched covariance assumptions. Preliminary MATLAB results on linear and first-story hysteretic shear buildings demonstrate feasible joint state--parameter identification and scenario-dependent accuracy trade-offs. The unscented method reduces hysteretic-parameter errors in the damaged elevated-noise benchmark but does not consistently outperform the Jacobian method and incurs higher runtime. Broader numerical and comparative experimental validation remain necessary. 

\appendix
\section{Detailed derivation of the unscented nonlinear recursive input-rejection estimator}\label{app:derivation}
\subsection{Notation, distributions, and assumptions}
Let $n$ be the augmented-state dimension, $p$ the measurement dimension, and $m$ the number of unknown input components, with $p>m$ for a nontrivial state-correction subspace. The fixed matrices $\bG\in\mathbb R^{n\times m}$ and $\bH\in\mathbb R^{p\times m}$ satisfy $\operatorname{rank}(\bH)=m$. Let $\mathcal Y_k=\sigma(\by_0,\dots,\by_k)$ denote the observation history. Denote the estimated-state error by $\widetilde\bx_k^\pm=\bx_k-\hat\bx_k^\pm$, and interpret $\bP_k^\pm$ as the propagated filter approximation to the centered error covariance $\Cov(\widetilde\bx_k^\pm)$. In general, the error second moment satisfies
\begin{equation*}
\E[\be\be^T]=\Cov(\be)+\E[\be]\E[\be]^T.
\end{equation*}
The two coincide only when the error mean vanishes; neither covariance calibration nor unbiasedness is assumed to follow from the numerical recursion. Noise is assumed zero mean and white, with $\E[\bw_{k-1}\bw_{k-1}^T]=\bQ_{k-1}$ and $\E[\bv_k\bv_k^T]=\bR_k$. Process and measurement noise are mutually independent at all indices in the matched benchmark. The unknown input is arbitrary and is \emph{not} modeled probabilistically. This distinction requires sigma points over $\bx$, not over $\bd$.

\subsection{Left inverse, projection and the exact rejection identities}
Since $\bH^T\bH$ is invertible, define $\bE=(\bH^T\bH)^{-1}\bH^T$. Then
\begin{align}
\bE\bH&=(\bH^T\bH)^{-1}\bH^T\bH=\I_m,\\
\bL\bH&=\bG\bE\bH=\bG,\\
\bD\bH&=(\I_p-\bH\bE)\bH=\mathbf0,\\
\bD^2&=\bD,\qquad \bD^T=\bD.
\end{align}
The last identity uses the Euclidean left inverse; alternative noise-weighted projectors can be used, but they must be derived and applied consistently. A complete QR factorization or SVD of $\bH$ supplies an orthonormal matrix $\bU$ spanning $\ker\bH^T$ and satisfying $\bU^T\bU=\I_{p-m}$, $\bU\bU^T=\bD$.

\subsection{Exact input-free identity at the time-update level}
Starting from Eq.~\eqref{eq:process}, insert $\bG_{k-1}=\bL_{k-1}\bH_{k-1}$ and the previous observation $\by_{k-1}=h_{k-1}(\bx_{k-1})+\bH_{k-1}\bd_{k-1}+\bv_{k-1}$:
\begin{align}
\bx_k&=f_{k-1}(\bx_{k-1})+\bL_{k-1}\bH_{k-1}\bd_{k-1}+\bw_{k-1}\\
&=f_{k-1}(\bx_{k-1})-\bL_{k-1}h_{k-1}(\bx_{k-1})+\bL_{k-1}\by_{k-1}+\bw_{k-1}-\bL_{k-1}\bv_{k-1}\\
&=\sA_{k-1}(\bx_{k-1})+\bL_{k-1}\by_{k-1}+\bw_{k-1}-\bL_{k-1}\bv_{k-1}.\label{eq:exact-id}
\end{align}
There is no $\bd_{k-1}$ anywhere in Eq.~\eqref{eq:exact-id}. This identity is \emph{exact}; nonlinear approximation is introduced only to evaluate distributions of $\sA(\bx)$ and subsequent approximate moments.

\subsection{Sigma-point generation, weights and numerical safeguards}
Following the scaled unscented transformation \cite{JulierScaled}, for mean $\bm\mu\in\mathbb R^n$ and covariance $\bP\succeq0$, choose $\alpha>0$, $\beta_{\rm UT}$ and $\kappa$ such that $n+\lambda>0$, where $\lambda=\alpha^2(n+\kappa)-n$. For $j=1,\ldots,n$, let $\bS$ be a square root satisfying $\bS\bS^T=(n+\lambda)\bP$. Define
\begin{align}
\mathcal X^{(0)}&=\bm\mu,\\
\mathcal X^{(j)}&=\bm\mu+\bS_{:j},&\mathcal X^{(j+n)}&=\bm\mu-\bS_{:j},\\
W_0^{(m)}&=\frac{\lambda}{n+\lambda},&W_0^{(c)}&=\frac{\lambda}{n+\lambda}+(1-\alpha^2+\beta_{\rm UT}),\\
W_j^{(m)}&=W_j^{(c)}=\frac{1}{2(n+\lambda)},&j&=1,\ldots,2n.
\end{align}
For a map $g:\mathbb R^n\to\mathbb R^r$, compute $\mathcal Z^{(i)}=g(\mathcal X^{(i)})$. Then
\begin{align}
\bar\bz&=\sum_{i=0}^{2n}W_i^{(m)}\mathcal Z^{(i)},\\
\bP_{zz}&=\sum_{i=0}^{2n}W_i^{(c)}(\mathcal Z^{(i)}-\bar\bz)(\mathcal Z^{(i)}-\bar\bz)^T,\\
\bP_{xz}&=\sum_{i=0}^{2n}W_i^{(c)}(\mathcal X^{(i)}-\bm\mu)(\mathcal Z^{(i)}-\bar\bz)^T.\label{eq:utmom}
\end{align}
No derivative of $g$ is calculated. An implementation should symmetrize floating-point covariance matrices and use numerically justified positive-semidefinite regularization, reporting how frequently such intervention is necessary. Parameter projection must be identical between competitors, because clipping means and sigma points changes the effective estimator.

\subsection{First unscented transformation: time prediction}
Take $g=\sA_{k-1}=f_{k-1}-\bL_{k-1}h_{k-1}$. Applying Eq.~\eqref{eq:utmom} to $\hat\bx_{k-1}^+,\bP_{k-1}^+$ gives $\bar\ba_k$, $\bP_{aa,k}$, and $\bP_{xa,k}$. From the exact identity~\eqref{eq:exact-id}, subtract the predicted mean:
\begin{align}
\hat\bx_k^-&=\bar\ba_k+\bL_{k-1}\by_{k-1},\\
\widetilde\bx_k^-&=\big[\sA_{k-1}(\bx_{k-1})-\bar\ba_k\big]+\bw_{k-1}-\bL_{k-1}\bv_{k-1}.\label{eq:pred-err}
\end{align}
Define $\bm\epsilon_a=\sA_{k-1}(\bx_{k-1})-\bar\ba_k$ and $\bC_{av}=\Cov(\bm\epsilon_a,\bv_{k-1})$. Assuming the new process noise is independent of the transformation error and previous sensor noise, the centered error covariance is exactly
\begin{align}
\Cov(\widetilde\bx_k^-)={}&\Cov(\bm\epsilon_a)+\bQ_{k-1}+\bL_{k-1}\bR_{k-1}\bL_{k-1}^T\\
&-\bC_{av}\bL_{k-1}^T-\bL_{k-1}\bC_{av}^T.\label{eq:fullpred}
\end{align}
If the error has nonzero mean, its second moment additionally contains the outer product of that mean. The transformed mean estimate is random across realizations, so $\Cov(\bm\epsilon_a)$ must not generally be replaced by the unconditional covariance of $\sA(\bx)$ alone. The implemented recursion approximates this transformation-error covariance by the UT covariance and omits the displayed cross terms, as in the original NRIRE. Appendix~\ref{app:correlation} describes the assumptions and benchmark-specific justification. In particular, conditioning on the full observation history does not generally preserve zero measurement-noise mean; Eq.~\eqref{eq:prediction} is the adopted predictor, not an exact conditional expectation.
\subsection{Second unscented transformation: predicted observation moments}
Draw a new sigma-point set from $(\hat\bx_k^-,\bP_k^-)$ and evaluate $\mathcal Y_k^{(i)}=h_k(\mathcal X_k^{-(i)})$. Then
\begin{align}
\bar\by_k&=\sum_iW_i^{(m)}\mathcal Y_k^{(i)},\\
\bP_{yy,k}&=\sum_iW_i^{(c)}(\mathcal Y_k^{(i)}-\bar\by_k)(\mathcal Y_k^{(i)}-\bar\by_k)^T,\\
\bP_{xy,k}&=\sum_iW_i^{(c)}(\mathcal X_k^{-(i)}-\hat\bx_k^-)(\mathcal Y_k^{(i)}-\bar\by_k)^T.
\end{align}
The sensor noise $\bv_k$ has not been included in the sigma-point map and is added once in the innovation covariance $\bS_k=\bP_{yy,k}+\bR_k$. Since $\bd_k$ has no statistical prior, $\bH_k\bd_k$ is not used to generate sigma points. It will disappear from the projected innovation by construction.

\subsection{Derivation of the constrained minimum-variance gain}
Let $\br_k=\by_k-\bar\by_k$ and set $\bK=\bar\bK\bU^T$ with arbitrary $\bar\bK\in\mathbb R^{n\times(p-m)}$. Because $\bU^T\bH=0$, $\bK\bH=0$. Define the input-free projected innovation $\bz_k=\bU^T\br_k$. Under the approximated nonlinear moments,
\begin{align}
\bS_z&=\Cov(\bz_k)=\bU^T(\bP_{yy}+\bR)\bU,\\
\bP_{xz}&=\Cov(\widetilde\bx_k^-,\bz_k)=\bP_{xy}\bU.
\end{align}
The updated estimation error is $\widetilde\bx_k^+=\widetilde\bx_k^--\bar\bK\bz_k$. Expanding yields
\begin{equation}\bP^+=\bP^--\bar\bK\bP_{xz}^T-\bP_{xz}\bar\bK^T+\bar\bK\bS_z\bar\bK^T.\label{eq:Pexp}
\end{equation}
Differentiating $\tr(\bP^+)$ with respect to $\bar\bK$ gives
\begin{equation}\frac{\partial\tr(\bP^+)}{\partial\bar\bK}=-2\bP_{xz}+2\bar\bK\bS_z.
\end{equation}
For positive-definite $\bS_z$, the minimizer is $\bar\bK^*=\bP_{xz}\bS_z^{-1}$. Hence
\begin{equation}\bK^*=\bP_{xy}\bU[\bU^T(\bP_{yy}+\bR)\bU]^{-1}\bU^T.
\end{equation}
Completing the square establishes the minimum in the positive-semidefinite order:
\begin{equation}
\bP^+(\bar\bK)-\bP^+(\bar\bK^*)=(\bar\bK-\bar\bK^*)\bS_z(\bar\bK-\bar\bK^*)^T\succeq0.
\end{equation}
For truncation, write $\bS_z=\bV\bm\Sigma\bV^T$ for a positive-semidefinite projected covariance. Retain $\bV_r,\bm\Sigma_r$ with strictly positive singular values above the relative threshold. The same derivation in the retained subspace gives $\bT_r=\bP_{xy}\bU\bV_r$, $\bF_r=\bT_r\bm\Sigma_r^{-1}$, $\bK=\bF_r\bV_r^T\bU^T$, and $\bP^+=\bP^--\bF_r\bT_r^T-\bT_r\bF_r^T+\bF_r\bm\Sigma_r\bF_r^T$. If no direction is retained, the gain is zero. This is the implemented update before covariance repair and posterior clipping. This minimizes the posterior trace \emph{within the linear-gain family and adopted approximate moments}; it is not a proof that a nonlinear Bayesian conditional mean has been recovered.

\subsection{Posterior covariance, symmetry, and covariance-form equivalence}
Substituting $\bK$ into Eq.~\eqref{eq:Pexp} and expanding in unprojected coordinates gives Eq.~\eqref{eq:post}. If the gain is the exact minimizer for the approximated covariances, then $\bK\bS\bU=\bP_{xy}\bU$, and the posterior covariance can also be written as
\begin{equation}\bP^+=\bP^- -\bP_{xy}\bU[\bU^T\bS\bU]^{-1}\bU^T\bP_{xy}^T,\end{equation}
which is positive semidefinite when the joint moment matrix is consistent. For nonlinear models and separately computed sigma-point clouds, the equivalent forms may differ numerically after clipping or regularization. The expanded form displays the cross-covariances explicitly and is useful for diagnostic checking. Unlike a conventional Joseph update with a measurement Jacobian, this expression uses the directly computed $\bP_{xy}$.

\subsection{Limit to the Jacobian formulation}
For affine maps $f(\bx)=\bF\bx+\bff$ and $h(\bx)=\bC\bx+\bc$, sigma-point moment identities give $\Cov(\sA(\bx))=(\bF-\bL\bC)\bP(\bF-\bL\bC)^T$, $\bP_{xy}=\bP^-\bC^T$, and $\bP_{yy}=\bC\bP^-\bC^T$ exactly, up to numerical precision. Thus the UT version reduces to the same input-rejecting linear-gain recursion as the Jacobian version \emph{under identical covariance assumptions}. For nonlinear maps the algorithms differ in their moment approximation, not in their cancellation constraints.

\section{Reused-measurement noise and scope of the covariance approximation}\label{app:correlation}
At the previous correction, the noise enters the estimation error through $-\bK_{k-1}\bv_{k-1}$. If the predicted state, gain and true state are independent of the current measurement noise, then $\Cov(\widetilde\bx_{k-1}^+,\bv_{k-1})=-\E[\bK_{k-1}]\bR_{k-1}$ (or $-\bK_{k-1}\bR_{k-1}$ in a fixed-gain local calculation). In general this is nonzero, even if primitive process and sensor noises are mutually independent. A first-order local expansion of the transformation error therefore gives cross terms involving $\bJ_{\sA}\bK_{k-1}\bR_{k-1}\bL_{k-1}^T$ and its transpose in Eq.~\eqref{eq:fullpred}. Neither implementation introduces a separate correlated-noise estimator.

For the adopted four-channel benchmark, $\bH=[0,0,0,1/m_3]^T$, so $\bK$ has a zero fourth column and $\bL$ has only its fourth column nonzero. Diagonal Gaussian sensor noise implies that the fourth sensor noise is independent of the three correction-channel noises. Under causal initialization independent of the initial fourth sensor noise and temporally independent measurement noise, the posterior estimate does not depend on the contemporaneous fourth sensor noise: its prediction and gain depend only on past observations and its correction excludes the fourth channel. The true state is likewise independent of this sensor noise. Hence $\Cov(\bm\epsilon_a,\bL\bv_{k-1})=0$ in this benchmark, even for the nonlinear map. The same conclusion does not hold for arbitrary correlated sensor noise or arbitrary feedthrough geometry. This channel-separation argument justifies omission of the relevant cross terms here; it does not make the UT covariance exact or prove an exact conditional mean given the full observations.

Finally, exact rejection of the explicit input terms is distinct from statistical unbiasedness. Nonlinear moment approximation, an imperfect initial state distribution, model mismatch and posterior projection can all contribute bias. The covariance-minimizing gain is optimal within its adopted moment model and retained linear correction family; it is not a claim of globally minimum mean-square error among arbitrary nonlinear estimators.

\end{document}